\documentclass[final,5p,times,twocolumn,authoryear]{elsarticle}
\usepackage{lineno}
\usepackage{hyperref}
\usepackage{subfig}
\usepackage{multirow}
\usepackage[fleqn]{amsmath}
\usepackage{booktabs}
\usepackage{algorithmic}
\usepackage{enumerate}
\usepackage{array}
\usepackage{gensymb}
\usepackage{stfloats}
\fnbelowfloat
\usepackage{url}
\biboptions{sort}
\usepackage{color}
\usepackage{amssymb}
\usepackage{arydshln}

\usepackage{threeparttable}
\usepackage[font=small,labelfont=bf,labelsep=none]{caption}
\usepackage[marginal]{footmisc}

\usepackage{enumitem}
\usepackage{siunitx}

\usepackage{listings}
\usepackage{xcolor}
\usepackage{float}

\usepackage[ruled,vlined]{algorithm2e}

\usepackage{colortbl}
\usepackage{graphicx}

\begin{document}

% Reserve space for the arXiv stamp on the first page only.
\AddToHookNext{shipout/before}{\advance\hoffset by 4mm\relax}

	\begin{frontmatter}

        \title{InfraGen: Metric-Anchored and Morphology-Consistent Generative 3D Reconstruction \\of Roadside Infrastructure from Sparse Street-view Images}
        
		\author[liesmars]{Chong Liu}

        \author[liesmars]{Mingyu Xie}

        \author[sichuan]{Yang Jia}

        \author[liesmars]{Zhen Dong}
        
        \author[liaoning]{Liying Wang\corref{correspondingauthor}}
        \ead{wangliying@lntu.edu.cn}
		
        \cortext[correspondingauthor]{Corresponding author.}
		\address[liesmars]{State Key Laboratory of Information Engineering in Surveying, Mapping and Remote Sensing (LIESMARS), Wuhan University, Wuhan 430079, China}
        \address[sichuan]{Sichuan Highway Planning, Survey, Design and Research Institute Ltd, Chengdu 610000, China}
        \address[liaoning]{School of Geomatics, Liaoning Technical University, Fuxin 123000, China}
	
		\begin{abstract}
        Reconstructing roadside infrastructure from street-view imagery supports urban mapping and infrastructure inventory, but sparse viewpoints and occlusion limit the geometric completeness of conventional multi-view reconstruction. Single-view 3D generative models can infer complete shapes from partial observations, yet their outputs remain unscaled and morphologically inconsistent across repeated instances. We propose InfraGen, a test-time optimization framework that combines generative shape completion with geometric constraints to recover metric-anchored and morphology-consistent roadside infrastructure without retraining the generative model or requiring LiDAR as reconstruction input. InfraGen selects a reliable primary view for SAM3D-Objects initialization, aligns the generated object through differentiable multi-view rendering with two complementary objectives, view-space projective alignment and metric-space spatial anchoring, and applies consensus-driven skeleton unification with per-instance multi-view consistency verification to transfer reliable exemplar structures across morphologically similar instances. Experiments on the Shanghai, Wuhan, and Nanjing subsets of WHU-Infra3D (2,846 valid objects across 10 infrastructure categories) show that InfraGen reduces the overall micro-averaged Chamfer Distance from 0.1113\,m to 0.0767\,m (macro-averaged from 0.1382\,m to 0.0729\,m) and increases the reconstruction success rate (CD$<0.5$\,m) from 83.59\% to 96.49\% (SR@0.1\,m from 51.65\% to 79.13\%) under sparse street-view conditions, while running 20.2$\times$ faster than known-pose COLMAP.
        \end{abstract}


	\end{frontmatter}
    % \linenumbers
	
% -----------------------------------------------------------
% 1. INTRODUCTION
% -----------------------------------------------------------
    \section{Introduction}
    
    Object-level 3D models of roadside infrastructure, such as street lights, traffic signs, and bollards, are important components of urban mapping and digital twins, supporting infrastructure inventory and asset management \citep{ketzler2020digital,dembski2020urban,jiang2021digital}. Beyond identifying and locating these assets, their reconstruction requires recovering object geometry with real-world dimensions and spatial placement \citep{zhou2022street,liu2026svii}. This paper investigates how sparse street-view observations can be combined with generative shape priors to reconstruct metric-anchored and morphology-consistent roadside infrastructure.

    Existing infrastructure modeling pipelines often start from Mobile Mapping Systems (MMS) equipped with LiDAR and cameras \citep{zhou2022street,liu2025training}. Although LiDAR provides metric measurements, it increases acquisition cost, provides limited texture, and may still miss surfaces because of scanning angle limitations. Street-view imagery offers a more economical and texture-rich alternative, but it faces a different bottleneck under vehicular capture \citep{rematas2022urban,guo2023streetsurf}. Cameras move along fixed driving trajectories and record frames at discrete intervals; many roadside objects are therefore observed from only a few similar directions. Object regions facing away from the camera, such as the backside of a trash bin, may never be visible. Under these sparse and biased observations, traditional Multi-View Stereo (MVS) and learning-based 3D reconstruction methods, from neural radiance fields (NeRF) \citep{mildenhall2021nerf} and 3D Gaussian Splatting (3DGS) \citep{kerbl2023gaussians} to recent feed-forward approaches, often produce incomplete geometry, floating artifacts, or unstable metric alignment.
    
    Recent single-image 3D generative models, including SAM3D-Objects, offer a useful complement to correspondence-based reconstruction because they can infer complete object shapes from partial visual evidence \citep{hong2024lrm,tochilkin2024triposr,chen2026sam}. This generative completion ability is well matched to sparse street-view observations, where the visible region of an object is often incomplete. However, a plausible completed shape does not by itself establish the object's real-world dimensions and spatial placement. First, single-image generation operates in an arbitrary and unscaled local coordinate system, so the generated object lacks reliable metric scale and may drift from its real-world location. Second, repeated infrastructure assets along a road should share stable morphology, but independent generative reconstruction is sensitive to viewpoint, occlusion, and stochastic model behavior. The challenge is therefore to retain the completion ability of generative models while constraining their outputs by the available geometric observations and the shared morphology of repeated assets.

\begin{figure}[htbp]
        \centering
        \includegraphics[width=\linewidth]{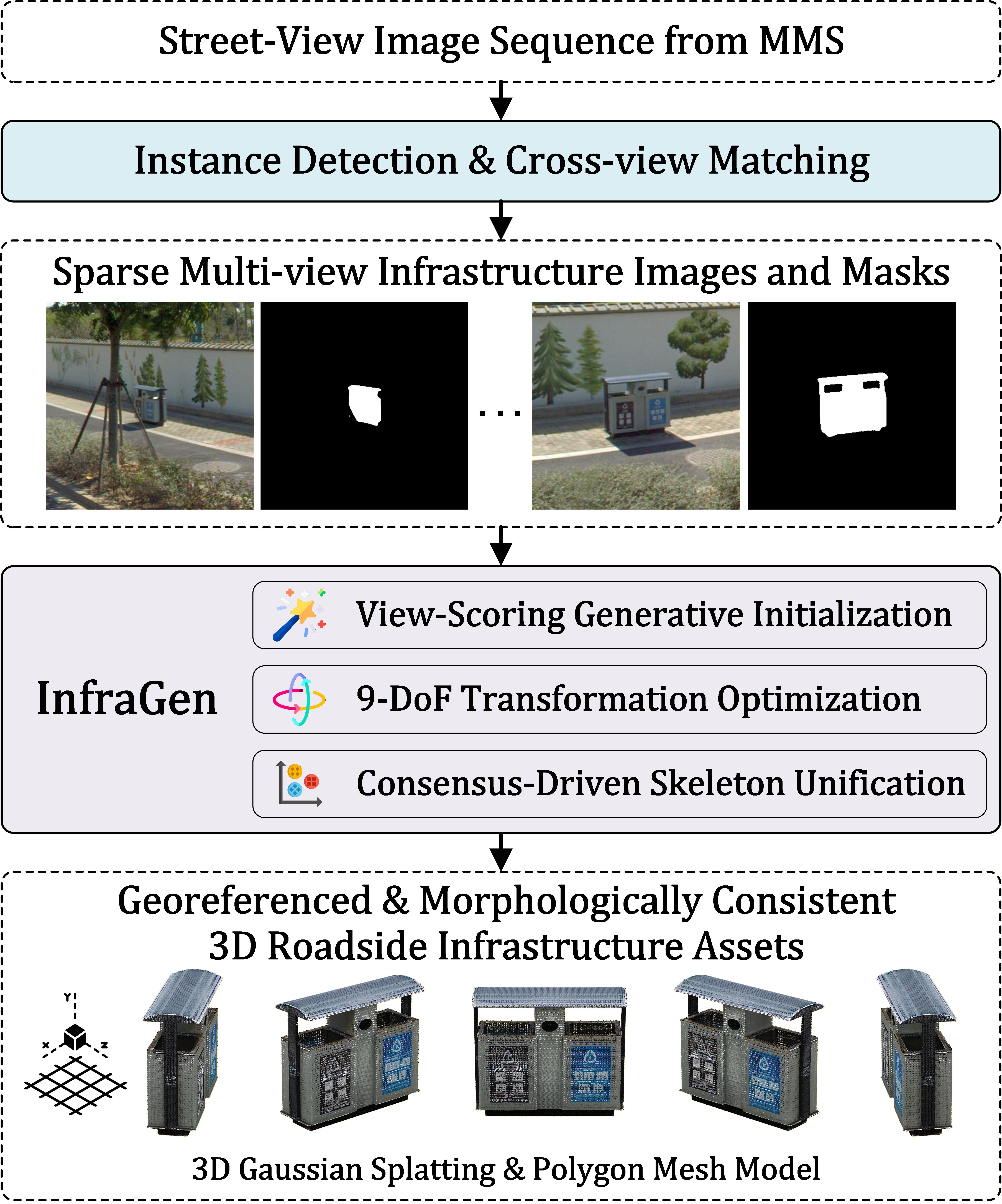}
        \caption{Concept overview of the proposed InfraGen framework. Starting from sparse multi-view street images and their corresponding instance masks, an optimally selected primary view provides the initial 3D shape generation. This unscaled 3D model is further refined via geometry-informed 9-DoF optimization and a subsequent consensus-driven skeleton unification step, ultimately outputting georeferenced and morphologically consistent 3D roadside infrastructure assets.}
        \label{fig:intro}
    \end{figure}

    To address this challenge, we propose InfraGen, a test-time optimization framework that combines single-image generative shape priors with sparse multi-view geometric constraints for roadside infrastructure reconstruction. The generated object is anchored to real-world Euclidean space through a geometry-constrained differentiable rendering loop, where sparse multi-view masks, camera calibration, and upstream 3D object coordinates jointly constrain the 9-DoF transformation. A consensus-driven skeleton unification step then regularizes repeated assets at the subgroup level to reduce instance-specific generative artifacts. As illustrated in Fig.~\ref{fig:intro}, InfraGen focuses on the instance-level reconstruction back-end. For each target instance, the inputs to InfraGen are cross-view-associated image observations of the same object, their corresponding instance masks, calibrated camera parameters, and a coarse 3D object coordinate. These inputs can be supplied by existing multi-view object detection, tracking, and geo-localization methods \citep{nassar2020geograph,chaabane2021end,wilson2022object,liu2026svii}. InfraGen then outputs a georeferenced 3D infrastructure asset with consistent morphology.

    The main contributions of this paper are summarized as follows:
    \begin{itemize}
        \item \textbf{A test-time optimization framework for generative infrastructure reconstruction is proposed.} InfraGen uses single-image 3D generation as a completion prior and then constrains the generated object with sparse multi-view geometry, allowing the pipeline to move from visually plausible shape completion to metrically anchored infrastructure modeling without additional network retraining.
        
        \item \textbf{A geometry-informed multi-view optimization mechanism is designed for metric anchoring.} It reduces generative spatial drift and scale ambiguity by estimating the 9-DoF transformation of the generated 3DGS object through differentiable multi-view rendering, jointly guided by view-space projective alignment and metric-space spatial anchoring.
        
        \item \textbf{A consensus-driven skeleton unification module with consistency guarding is introduced for morphology consistency.} DINOv2-based intra-class clustering discovers morphological subgroups, a confidence-weighted reliability score selects exemplar skeletons using post-optimization quality and observation coverage, and a per-instance multi-view silhouette consistency fallback guard prevents negative structural transfer.
    \end{itemize}

    \section{Related Work}
    
    This section is organized along two complementary lines of work that underpin our approach. We first review methods for 3D reconstruction of roadside infrastructure, tracing the evolution from traditional photogrammetry to modern neural rendering techniques (Section~\ref{sec:recon_infra}). We then survey recent advances in 3D generative models (Section~\ref{sec:gen_models}), focusing on data-driven approaches that aim to produce complete and reliable geometry from sparse, single-view, or heavily occluded observations.
    
    \subsection{3D Reconstruction of Roadside Infrastructure}
    \label{sec:recon_infra}
    Traditional high-precision modeling of urban infrastructure heavily relies on LiDAR-equipped Mobile Mapping Systems (MMS) and point-cloud-driven or image-assisted infrastructure recognition, inventory, and modeling pipelines \citep{zhou2022street,liu2025training,justo2021scan,davletshina2024automating,pan2022enriching,mi2021twostage,wang2017sigvox}. Datasets such as WHU-Urban3D provide semantic and instance annotations for large-scale urban point clouds, supporting object-level scene understanding \citep{han2024whuurban3d}. While these systems provide absolute metric scale and dense geometric measurements, they are cost-prohibitive, typically lack dense photo-realistic textures, and suffer from scanning occlusions that result in incomplete asset surfaces, making complete structural reconstruction of infrastructure assets still challenging \citep{wong2025image,yang2026enhancing}. Hybrid approaches also combine images and LiDAR point clouds within neural implicit representations to improve street-scene surface reconstruction \citep{shi2025accurate}. 

    Alternatively, vision-based methods relying on cost-effective street-level imagery offer rich semantic and textural information \citep{brilakis2011progressive,liu2026svii,fu2026unleashingunleashing}. At the object level, calibrated multi-view images and geometric shape constraints have been used to recover the position, orientation, and dimensions of traffic signs \citep{soheilian2013detection}. Conventional Multi-View Stereo (MVS) algorithms (e.g., COLMAP; \citealp{schoenberger2016colmap}) and modern neural rendering methods, ranging from canonical radiance-field models such as NeRF \citep{mildenhall2021nerf}, Instant-NGP \citep{mueller2022instant}, Mip-NeRF 360 \citep{barron2022mipnerf360}, Zip-NeRF \citep{barron2023zipnerf}, and Block-NeRF \citep{tancik2022blocknerf} to surface- and Gaussian-based formulations such as Neuralangelo \citep{li2023neuralangelo}, 3D Gaussian Splatting \citep{kerbl2023gaussians}, and Street Gaussians \citep{yan2024street}, have achieved remarkable novel view synthesis and scene reconstruction results. PriNeRF further incorporates scene priors and jointly optimizes camera parameters with radiance fields for urban novel view synthesis with fewer input views \citep{chen2024prinerf}.

    In parallel, feed-forward geometry reconstruction paradigms such as DUSt3R \citep{wang2024dust3r}, MASt3R \citep{leroy2024grounding}, MVSplat \citep{chen2024mvsplat}, VGGT \citep{wang2025vggt}, AMB3R \citep{wang2026amb3r}, SparseSplat \citep{zhang2026sparsesplat}, GaussFusion \citep{zhu2026gaussfusion}, and the training-free instance-aware sparse-view reconstruction framework of \citet{xia2025training} further push fast, metric-scale, and generative-assisted 3D reconstruction toward stronger robustness in sparse and in-the-wild settings. However, their success is still largely predicated on sufficiently informative observations or stronger learned priors. In the context of automated driving datasets and vehicular mobile mapping, cameras are constrained by fixed trajectories and discrete capture intervals, causing extreme sparse-view scenarios and persistently missing viewing angles (e.g., the occluded backside of a roadside utility pole). Under such severe sparse observational constraints, multi-view consistency breaks down, often inducing fragmented meshes, catastrophic geometric artifacts, and severe spurious floating geometry. This necessitates a paradigm shift from pure correspondence-seeking geometric reconstruction to prior-guided full shape inference from partial observations.
    
    \subsection{3D Generative Models}
    \label{sec:gen_models}
    Recent advancements in Vision Foundation Models (VFMs) have spurred a revolution in 3D generative modeling. Optimization-based text-to-3D frameworks, such as DreamFusion \citep{poole2022dreamfusion}, Magic3D \citep{lin2023mag3c3d}, and ProlificDreamer \citep{wang2023prolificdreamer}, demonstrate how powerful 2D diffusion priors can be lifted into 3D representations. Building on this trend, feed-forward image-conditioned models, such as Zero-1-to-3 \citep{liu2023zero123}, LRM \citep{hong2024lrm}, CRM \citep{wang2024crm}, TripoSR \citep{tochilkin2024triposr}, Wonder3D \citep{long2024wonder3d}, and LGM \citep{tang2024lgm}, leverage large-scale 3D or multi-view data to encode strong geometric priors, enabling fast reconstruction of complete and high-fidelity 3D topology from sparse observations. Such progress is further enabled by robust visual foundation backbones and curated 3D data resources, exemplified by DINOv2 \citep{oquab2023dinov2} and Objaverse \citep{deitke2023objaverse}. Along this line, recent studies such as SAM3D-Objects \citep{chen2026sam}, Cue3D \citep{li2026cue3d}, and UniRecGen \citep{huang2026unirecgen} further advance single-image 3D generation by improving occluded region reconstruction, analyzing the role of monocular cues, and explicitly connecting generative completion with multi-view reconstruction. In particular, SAM3D-Objects takes a single-view image and a precise foreground mask derived from the Segment Anything Model (SAM) \citep{kirillov2023segment} as input, uses a transformer-based encoder to lift localized 2D semantics into a 3D structural representation, and decodes them into explicit 3D Gaussian attributes or mesh-ready geometry. These generated 3D models offer a promising solution to the severe occlusion bottleneck faced by sparse infrastructure reconstruction.
    
    However, directly transferring these generative models to industrial digital twin applications remains challenging \citep{hong2024lrm,tochilkin2024triposr,chen2026sam}. First, most feed-forward 3D generation methods operate in an arbitrary, unscaled local coordinate system without absolute metric anchoring, leading to scale ambiguity and spatial drift. Second, their outputs remain sensitive to the input viewpoint, so independently reconstructed yet identical infrastructure assets may exhibit inconsistent local geometry. Therefore, practical deployment requires not only generative initialization, but also geometry-informed metric alignment and consensus-driven structural unification under real-world physical constraints.

    \begin{figure*}[t]
        \centering
        \includegraphics[width=\textwidth]{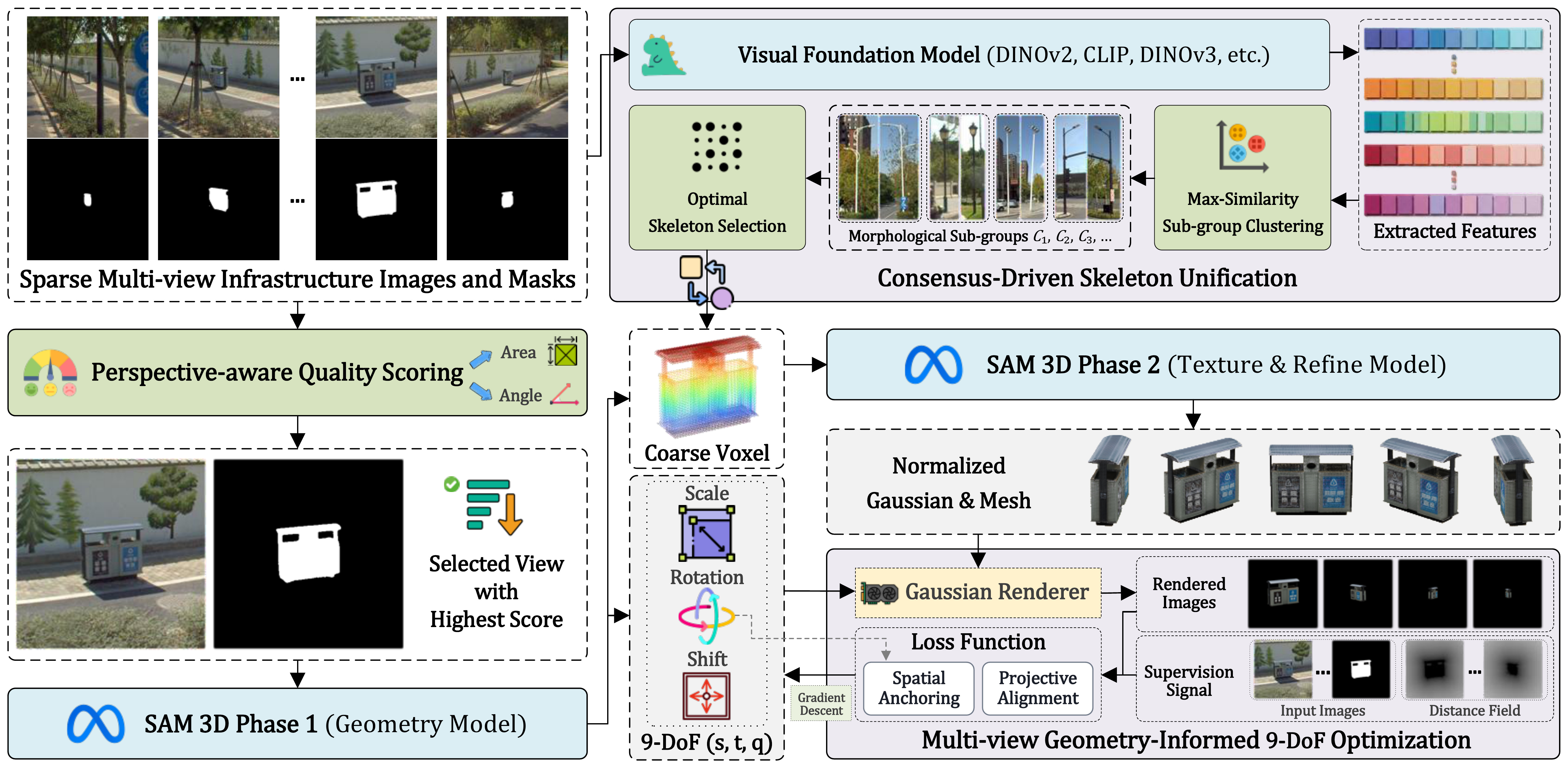}
        \caption{Overview of the proposed InfraGen framework. Given sparse multi-view street observations of a target infrastructure object, an optimal primary view is first selected to trigger SAM3D-Objects for initial 3D shape generation. The resulting unscaled 3D model is then anchored to metric Euclidean space through geometry-informed 9-DoF optimization with multi-view differentiable rendering. Finally, morphologically similar instances are grouped by DINOv2-based clustering, and a consensus-driven skeleton unification strategy is applied to improve structural consistency across identical asset categories.}
        \label{fig:workflow}
    \end{figure*}
    
    \section{Methodology}
    For each infrastructure instance, the input to InfraGen is a set of cross-view-associated observations of the same object:
    \begin{equation}
        \mathcal{X} = \{I_i, M_i, \mathbf{K}_i, \mathbf{T}_i\}_{i=1}^N, \quad \mathbf{X}_{\text{target}},
    \end{equation}
    where $I_i$ denotes the image crop in view $i$, $M_i$ is the corresponding instance mask, $\mathbf{K}_i$ and $\mathbf{T}_i$ are the camera intrinsics and extrinsics, and $\mathbf{X}_{\text{target}}$ is a coarse 3D object center. These inputs are assumed to be provided by an upstream multi-view perception pipeline that detects infrastructure objects, associates the same instance across views, and estimates its coarse 3D location \citep{nassar2020geograph,chaabane2021end,wilson2022object,liu2026svii}.
    
    Given these inputs, InfraGen converts an unconstrained generative 3D output into a metric-anchored and morphology-consistent infrastructure asset through three steps, as shown in Fig.~\ref{fig:workflow}. First, a view-scoring module selects the most reliable image-mask pair for SAM3D-Objects initialization. Second, a geometry-informed 9-degree-of-freedom (9-DoF) optimization estimates anisotropic scale $\mathbf{s} \in \mathbb{R}_{>0}^{1\times3}$, translation $\mathbf{t} \in \mathbb{R}^{1\times3}$, and 3-DoF rotation parameterized by a unit quaternion $\mathbf{q} \in \mathbb{S}^3 \subset \mathbb{R}^{1\times4}$ by differentiably rendering the generated 3D Gaussian Splatting (3DGS) object into sparse calibrated views. Third, a consensus-driven skeleton unification module groups repeated assets with similar morphology, transfers a reliable subgroup exemplar skeleton, and verifies per-instance multi-view silhouette consistency to suppress instance-specific generative artifacts without introducing negative structural transfer.
    
    \subsection{View-Scoring Guided Generative Initialization}
    \label{sec:view_scoring}

    To initialize the single-view 3D generator reliably, InfraGen first selects the most informative image-mask pair from the associated sequence. Although SAM3D-Objects and related Large Reconstruction Models can infer complete object shapes from one visual prompt, their output quality depends strongly on the chosen view. In sparse vehicular imagery, some views are too oblique, too occluded, or too low-resolution to provide a reliable prompt. InfraGen therefore scores all associated views of the target instance and selects a primary pair $(I_{\text{pri}}, M_{\text{pri}})$, which is fed to the generative backbone to produce the initial local 3DGS representation $\mathcal{G}_{\text{init}}$ and coarse transformation parameters.
    
    For each view $i$ in the associated sequence $\mathcal{X}$, a perspective-aware quality score $S_i$ is computed as follows:
    \begin{equation}
    S_i = \text{Area}(M_i) \cdot \exp\left(-\alpha \cdot \max(0, \theta_i - \theta_{\text{opt}})\right)
    \end{equation}
    where $\text{Area}(M_i)$ is the pixel area of the target mask, $\alpha$ is the penalty sharpness coefficient, and $\theta_{\text{opt}}$ denotes the tolerated pitch-angle threshold. The one-sided exponential term penalizes overly upward-looking views whose pitch angle $\theta_i$ exceeds $\theta_{\text{opt}}$, which is particularly important for tall roadside assets captured from near-under-view perspectives. Furthermore, for elongated high-elevation poles (\textit{Street Light}), we enforce a minimum viewing-distance gate $d_{\min} = 10.0\,\mathrm{m}$ based on the distance between camera center and $\mathbf{X}_{\text{target}}$ (falling back to all views if no frame satisfies $d_i \ge d_{\min}$). This prevents severely foreshortened close-range captures—where only the lower pole shaft is clearly visible while the upper luminaire arm is truncated or distorted—from dominating primary-view selection.
    
    The highest-scoring view and its mask are designated as the primary pair $(I_{\text{pri}}, M_{\text{pri}})$. These are fed into the generative backbone $\Phi(\cdot)$ to produce the initial 3D representation along with network-predicted transformation parameters $s_{\mathrm{net}}$ (scale), $t_{\mathrm{net}}$ (translation), and $q_{\mathrm{net}}$ (rotation):
    \begin{equation}
        (\mathcal{G}_{\text{init}}, s_{\mathrm{net}}, t_{\mathrm{net}}, q_{\mathrm{net}}) = \Phi(I_{\text{pri}}, M_{\mathrm{pri}})
    \end{equation}
    where $\Phi(\cdot)$ denotes the generative backbone that maps the primary image-mask pair to the initial 3D representation and coarse transformation parameters, $\mathcal{G}_{\text{init}}$ denotes the initial set of 3D Gaussian primitives in a local, scale-agnostic coordinate system, and $s_{\mathrm{net}} \in \mathbb{R}_{>0}^{1\times3}$, $t_{\mathrm{net}} \in \mathbb{R}^{1\times3}$, and $q_{\mathrm{net}} \in \mathbb{S}^3 \subset \mathbb{R}^{1\times4}$ are the coarse scale, translation, and unit-quaternion rotation parameters predicted by the model. Although $\mathcal{G}_{\text{init}}$ captures high-fidelity shape geometry, the initial transformation $\{s_{\mathrm{net}}, t_{\mathrm{net}}, q_{\mathrm{net}}\}$ still lacks absolute metric anchoring and suffers from spatial drift, necessitating the subsequent 9-DoF refinement to reach centimeter-level average Chamfer distance in our evaluation.
    
    \subsection{Geometry-Informed 9-DoF Transformation Optimization}
    \label{sec:9dof_optimization}

    To anchor the scale-agnostic initialization from Section~\ref{sec:view_scoring} into real-world metric space, InfraGen formulates pose and dimension estimation as test-time optimization: it renders the generated 3DGS object into the calibrated sparse views and adjusts its transformation until the rendered masks agree with the observed masks and the coarse 3D center prior. The optimized transformation is parameterized as $\mathbf{\Theta} = \{\mathbf{s}, \mathbf{t}, \mathbf{q}\}$, where $\mathbf{s} = [s_x, s_y, s_z] \in \mathbb{R}_{>0}^{1\times3}$ denotes anisotropic scaling, $\mathbf{t} \in \mathbb{R}^{1\times3}$ is the translation, and $\mathbf{q} \in \mathbb{R}^{1\times4}$ is a rotation quaternion normalized to the unit hypersphere $\tilde{\mathbf{q}} = \mathbf{q}/(\|\mathbf{q}\|_2 + \epsilon_q) \in \mathbb{S}^3$ at every forward step to avoid gimbal lock. Because the unit-norm constraint removes one degree of freedom, $\tilde{\mathbf{q}}$ parameterizes 3 effective rotational degrees of freedom in $\mathrm{SO}(3)$, forming a 9-degree-of-freedom (9-DoF) transformation together with $\mathbf{s}$ and $\mathbf{t}$. For axially symmetric roadside categories (\textit{Cylindrical Bollard}, \textit{Spherical Bollard}, \textit{Traffic Cone}, and \textit{Fire Hydrant}), narrow lateral baselines along vehicular trajectories can cause cross-sectional flattening along the viewing direction; we therefore lock their horizontal aspect ratio ($s_x / s_y = s_x^{(0)} / s_y^{(0)}$, reducing the parameterization to 8-DoF) to preserve circular cross-sections.

    Before iterative optimization, a depth-prior calibration initializes $\mathbf{\Theta}$ to a metric-consistent starting point. A scale ratio $r = d_{\text{prior}} / \delta_{z}$ is computed to align the unscaled generation with the real world. Here, $d_{\text{prior}}$ is the target depth derived by projecting the upstream coarse 3D object center $\mathbf{X}_{\text{target}}$ into the primary camera coordinate system, and $\delta_{z}$ represents the initial unscaled depth of the generated model (i.e., the $z$-component of the network-predicted translation $t_{\mathrm{net}}$). The TTO variables are initialized as $\mathbf{s}^{(0)} = r \cdot s_{\mathrm{net}}$, $\mathbf{t}^{(0)} = r \cdot t_{\mathrm{net}}$, and $\mathbf{q}^{(0)} = q_{\mathrm{net}}$, providing a metric-anchored starting point within the multi-view frustum intersection.
    
    \textbf{Differentiable 3DGS Assembly:} To maintain a fully differentiable pipeline, the local Gaussian centroids are first transformed into the primary-camera coordinate system by the optimized 9-DoF transformation and are subsequently mapped into the world coordinate system using the calibrated primary-view extrinsics. Let $N_G$ be the number of Gaussian primitives, and let $\mathbf{X}_{\text{local}}\in\mathbb{R}^{N_G\times3}$ collect their center positions in the scale-agnostic local coordinate system. Using a row-vector convention, the two transformations are written as
    \begin{equation}
        \label{eq:gs_assembly}
        \begin{aligned}
            \mathbf{X}_{c} &=
            \left(\mathbf{X}_{\text{local}}\odot\mathbf{s}\right)
            \mathbf{R}(\mathbf{q})^{\top}+\mathbf{1}_{N_G}\mathbf{t},\\
            \mathbf{X}_{\text{world}} &=
            \mathbf{X}_{c}\mathbf{J}_{\mathrm{cv}}\mathbf{R}_{w\rightarrow c}
            +\mathbf{1}_{N_G}\mathbf{t}_{c\rightarrow w},
        \end{aligned}
    \end{equation}
    where $\mathbf{X}_{c}\in\mathbb{R}^{N_G\times3}$ and $\mathbf{X}_{\text{world}}\in\mathbb{R}^{N_G\times3}$ collect the Gaussian center positions in the primary-camera and world coordinate systems, respectively; $\odot$ denotes row-wise element-wise multiplication; $\mathbf{1}_{N_G}\in\mathbb{R}^{N_G\times1}$ is an all-ones column vector broadcasting translations across all $N_G$ primitives; $\mathbf{R}(\mathbf{q})\in\mathrm{SO}(3)$ is the rotation matrix mapped from the unit quaternion $\tilde{\mathbf{q}}$; and $\mathbf{J}_{\mathrm{cv}}=\mathrm{diag}(-1,-1,1)$ is the fixed axis-flip matrix converting SAM3D-Objects' canonical camera frame to the standard OpenCV pinhole camera frame. The calibrated primary-view extrinsics are represented by the world-to-camera rotation $\mathbf{R}_{w\rightarrow c}\in\mathrm{SO}(3)$ and translation $\mathbf{t}_{w\rightarrow c}\in\mathbb{R}^{1\times3}$, with the camera center in world coordinates given by $\mathbf{t}_{c\rightarrow w}=-\mathbf{t}_{w\rightarrow c}\mathbf{R}_{w\rightarrow c}$ under the row-vector convention. The resulting world-space centers $\mathbf{X}_{\text{world}}$ are subsequently used for differentiable multi-view rendering and for computing the object centroid in the depth-anchoring loss. Correspondingly, the Gaussian local rotations and scales are composed with $\mathbf{R}(\mathbf{q})$, $\mathbf{J}_{\mathrm{cv}}$, the camera extrinsics, and $\mathbf{s}$ (with a lower scale bound of $2\times 10^{-3}\,\mathrm{m}$ to prevent singular 2D splat covariances) to preserve geometric consistency during refinement.
    
    \textbf{Joint Optimization Objective:} The parameters $\mathbf{\Theta}$ are iteratively refined through differentiable multi-view rendering by minimizing a composite objective $\mathcal{L}_{\text{total}}$. This objective consists of two complementary parts: view-space projective alignment, which matches the rendered object projection to multi-view observations, and metric-space spatial anchoring, which constrains the object in the real-world coordinate system:
    \begin{equation}
        \begin{aligned}
            \mathcal{L}_{\text{total}} ={}& \mathcal{L}_{\text{proj}} + \mathcal{L}_{\text{spatial}}, \\
            \mathcal{L}_{\text{proj}} ={}& \lambda_{m}\mathcal{L}_{\text{MSE}} + \lambda_{i}\mathcal{L}_{\text{IoU}} + \lambda_{b}\mathcal{L}_{\text{box}} + \lambda_{d}\mathcal{L}_{\text{dist}}, \\
            \mathcal{L}_{\text{spatial}} ={}& \lambda_{z}\mathcal{L}_{\text{depth}} + \lambda_{u}\mathcal{L}_{\text{upright}}
        \end{aligned}
    \end{equation}
    where $\mathcal{L}_{\text{proj}}$ denotes the view-space projective alignment objective, $\mathcal{L}_{\text{spatial}}$ denotes the metric-space spatial anchoring objective, and $\lambda_{m}$, $\lambda_{i}$, $\lambda_{b}$, $\lambda_{d}$, $\lambda_{z}$, and $\lambda_{u}$ are the balancing weights for the MSE, IoU, box-consistency, distance-field, depth-anchoring, and upright regularization terms, respectively.
    
    The two objective groups are defined as follows.
    
    1) \textbf{View-Space Projective Alignment:} A differentiable renderer projects the 3DGS into $N$ sparse views, generating continuous predicted opacity masks $\hat{M}_k \in [0,1]^{H_c\times W_c}$. To balance multi-scale observations whose foreground pixel areas can span two orders of magnitude across vehicular approaches, we assign each view a normalized square-root area weight $\tilde{\omega}_k = \omega_k / \sum_{j=1}^N \omega_j$ with $\omega_k = \sqrt{\text{Area}(M_k)}$. Pixel-wise and region-level silhouette alignment is enforced by Mean Squared Error (MSE) and soft Intersection-over-Union (IoU) losses:
    \begin{equation}
        \begin{aligned}
            \mathcal{L}_{\text{MSE}} ={}& \sum_{k=1}^N \frac{\tilde{\omega}_k}{|\Omega_k|} \sum_{p \in \Omega_k} \left(\hat{M}_k(p) - M_k(p)\right)^2, \\
            \mathcal{L}_{\text{IoU}} ={}& \sum_{k=1}^N \tilde{\omega}_k \left(1 - \frac{\sum_{p}\hat{M}_k M_k + \epsilon_{\text{iou}}}{\sum_{p}\left(\hat{M}_k + M_k - \hat{M}_k M_k\right) + \epsilon_{\text{iou}}}\right)
        \end{aligned}
    \end{equation}
    where $\Omega_k$ denotes the pixel domain of view $k$ (with $p \in \Omega_k$ in both sums) and $\epsilon_{\text{iou}}=0.1$ is a numerical smoothing constant. To improve robustness when the visible mask is partially truncated or split by occlusion (e.g., foliage or passing vehicles), a differentiable 2D soft bounding-box consistency term is further introduced. Specifically, we sum $\hat{M}_k$ along columns and rows to obtain 1D marginal mass distributions $m_{x,k}(u)$ and $m_{y,k}(v)$, and extract differentiable horizontal box boundaries over normalized coordinates $\tilde{u} \in [0,1]$ via Log-Sum-Exp soft extrema with temperature $\tau_{\text{box}} = 0.01$ (and analogously $\hat{y}_{\min,k}, \hat{y}_{\max,k}$ along $v$):
    \begin{equation}
        \begin{aligned}
            \hat{x}_{\min/\max,k} ={}& \mp\tau_{\text{box}}\ln\!\sum_{u}\exp\!\left(\ln m_{x,k}(u) \mp \frac{\tilde{u}}{\tau_{\text{box}}}\right) \\
            & \pm \tau_{\text{box}}\ln\!\sum_{u} m_{x,k}(u), \\
            \mathcal{L}_{\text{box}} ={}& \sum_{k=1}^N \tilde{\omega}_k \left(\ell_{\beta}(\hat{\mathbf{b}}_k, \mathbf{b}_k) + \frac{1}{2}\ell_{\beta}(\hat{\mathbf{c}}_k, \mathbf{c}_k) + \frac{1}{2}\ell_{\beta}(\hat{\mathbf{u}}_k, \mathbf{u}_k)\right)
        \end{aligned}
    \end{equation}
    where $\hat{\mathbf{b}}_k = [\hat{x}_{\min,k}, \hat{y}_{\min,k}, \hat{x}_{\max,k}, \hat{y}_{\max,k}]^\top$, $\hat{\mathbf{c}}_k$, and $\hat{\mathbf{u}}_k$ denote the differentiable 2D box boundaries, center, and width-height vector derived from $\hat{M}_k$, while $\mathbf{b}_k$, $\mathbf{c}_k$, and $\mathbf{u}_k$ are the corresponding ground-truth quantities extracted from $M_k$, and $\ell_{\beta}(\cdot,\cdot)$ is the Smooth $L_1$ loss ($\beta = 1.0$). This term constrains the overall projected envelope of the object and alleviates the tendency of silhouette-overlap optimization to over-shrink the scale when the observed mask is internally fragmented.
    
    To further suppress generative spatial drift and spurious floating geometry beyond the visual hull—and to provide smooth long-range gradients when an initial projection has zero overlap with $M_k$—a non-linear penalty based on the Euclidean Distance Transform (EDT) is introduced within the same view-space objective:
    \begin{equation}
        \mathcal{L}_{\text{dist}} = \sum_{k=1}^N \frac{\tilde{\omega}_k}{|\Omega_k|} \sum_{p \in \Omega_k} \hat{M}_k(p) \cdot \left( \frac{D_k(p)}{D_{\max}} \right)^\gamma
    \end{equation}
    where $D_k(p)$ is the EDT value of pixel $p$ relative to the target mask $M_k$, $D_{\max}=\sqrt{W_c^2+H_c^2}$ is the image diagonal used for normalization, and $\gamma=0.4$ is a power coefficient that amplifies boundary gradients while preventing gradient explosion at large distances.
    
    2) \textbf{Metric-Space Spatial Anchoring:} This objective anchors the generated object in the real-world coordinate system using upstream 3D localization and world-space orientation regularity. To improve metric stability under sparse observations, a per-view depth consistency loss is imposed on the transformed object centroid:
    \begin{equation}
        \begin{aligned}
            \mathcal{L}_{\text{depth}} ={}& \frac{1}{|\mathcal{V}_{d}|} \sum_{k \in \mathcal{V}_{d}} \left(z_{k}^{\text{pred}} - d_{k}^{\text{prior}}\right)^2, \\
            z_{k}^{\text{pred}} ={}& \mathbf{e}_3^{\top}\left(\mathbf{R}_{w\rightarrow c}^{(k)}\mathbf{X}_{\text{centroid}} + \left(\mathbf{t}_{w\rightarrow c}^{(k)}\right)^{\!\top}\right)
        \end{aligned}
    \end{equation}
    where $\mathcal{V}_{d}$ denotes the subset of views with valid depth priors, $\mathbf{e}_3 = [0,0,1]^\top$ is the third canonical basis vector extracting the camera-space depth component, $\mathbf{R}_{w\rightarrow c}^{(k)}$ and $\mathbf{t}_{w\rightarrow c}^{(k)}$ are the rotation and row-vector translation from world coordinates to the $k$-th camera frame, $\mathbf{X}_{\text{centroid}} \in \mathbb{R}^{3\times 1}$ is the mean position of the optimized Gaussian primitives in world coordinates, and $d_{k}^{\text{prior}}$ is obtained by projecting the upstream coarse 3D object center into view $k$. Thus, the depth prior comes from the preceding perception/localization output; InfraGen does not take LiDAR point clouds as reconstruction input.
    
    Roadside infrastructure typically adheres to a vertical orientation relative to the ground plane. Consistent with the column-vector transpose of the assembly transform in Eq.~\eqref{eq:gs_assembly}, the local vertical axis is first identified at initialization and its deviation from the world vertical axis $\mathbf{z}_{\text{world}}=[0,0,1]^\top$ is penalized throughout refinement:
    \begin{equation}
        \begin{aligned}
            \mathbf{a}^{*}_{\text{local}} &= \arg\max_{\mathbf{a}\in\{\pm\mathbf{e}_x,\pm\mathbf{e}_y,\pm\mathbf{e}_z\}} \left\langle \mathbf{R}_{w\rightarrow c}^{\top}\mathbf{J}_{\mathrm{cv}}\mathbf{R}(\mathbf{q}^{(0)})\mathbf{a},\, \mathbf{z}_{\text{world}} \right\rangle, \\
            \mathcal{L}_{\text{upright}} &= \frac{1}{3}\left\| \mathbf{R}_{w\rightarrow c}^{\top}\mathbf{J}_{\mathrm{cv}}\mathbf{R}(\mathbf{q})\mathbf{a}^{*}_{\text{local}} - \mathbf{z}_{\text{world}} \right\|_2^2
        \end{aligned}
    \end{equation}
    where $\mathbf{R}_{w\rightarrow c}^{\top}\mathbf{J}_{\mathrm{cv}}$ maps unit directions from the SAM3D-Objects canonical primary-camera frame into world coordinates. Since the generative model's local coordinate frame is not always semantically consistent across categories (e.g., the $z$-axis may be horizontal for flat traffic signs), this adaptive selection identifies whichever signed canonical axis is best aligned with the world vertical at initialization, and the optimization then constrains that axis to remain upright throughout refinement.

    \subsection{Consensus-Driven Skeleton Unification}
    To reduce morphological inconsistency among repeated infrastructure assets after metric alignment, InfraGen regularizes coarse 3D layouts at the subgroup level. While the 9-DoF optimization in Section~\ref{sec:9dof_optimization} places each generated object in the correct metric space, it cannot remove all stochasticity introduced by single-view generation: two street lights of the same physical design may still receive different inferred backsides, pole thicknesses, or coarse voxel layouts when initialized from different viewpoints. InfraGen therefore groups instances with similar visible morphology, transfers a reliable subgroup exemplar skeleton to regularize their coarse layouts, and applies a per-instance multi-view consistency guard to prevent negative structural transfer.
    
    \textbf{Distance-Aware Feature Extraction:} The first step represents each object by the most reliable views rather than by all available views. High-dimensional semantic embeddings are extracted from the original 2D observations using a Vision Foundation Model (VFM) such as CLIP \citep{radford2021learning}, DINO \citep{caron2021emerging}, DINOv2 \citep{oquab2023dinov2}, or DINOv3 \citep{simeoni2025dinov3}. To reduce the influence of distant or blurry captures, only the top-3 closest views are retained for each object; consistent with Section~\ref{sec:view_scoring}, \textit{Street Light} instances additionally enforce the minimum distance gate $d_{\min} = 10.0\,\mathrm{m}$ (with fallback to all views if none qualify) so that truncated close-range pole views do not corrupt luminaire-arm clustering. For each retained view, the background is masked out, and the object bounding box is cropped with a 10\% margin and padded to a square with a constant background before resizing. This distortion-free padding preserves the aspect ratio of slender infrastructure components, yielding an $L_2$-normalized feature vector $\mathbf{f}_u \in \mathbb{R}^{D}$ for each view $u$.
    
    \textbf{Max-Similarity Hierarchical Clustering:} The second step groups objects that share similar visible morphology. Averaging all view features is unreliable because some views may be occluded or captured from uninformative angles. Instead, InfraGen compares two objects by their best-matching retained views. For any two objects $A$ and $B$ within the same semantic class, their pairwise similarity is defined as
    \begin{equation}
        S(A, B) = \max_{u \in \mathcal{V}_A^{\text{top3}},\, v \in \mathcal{V}_B^{\text{top3}}} \langle \mathbf{f}_u, \mathbf{f}_v \rangle
    \end{equation}
    where $\mathcal{V}_A^{\text{top3}}$ and $\mathcal{V}_B^{\text{top3}}$ denote the top-3 closest views retained for objects $A$ and $B$, and $\langle \mathbf{f}_u, \mathbf{f}_v \rangle$ denotes cosine similarity because the feature vectors are $L_2$-normalized. The similarity is converted into a class-wise distance matrix, $D(A, B) = 1 - S(A, B)$, followed by hierarchical agglomerative clustering with average linkage inside each semantic class. This grouping avoids the bridge-link chaining artifacts of naive graph connected components while being less over-fragmented than complete linkage. The resulting partitions define morphology-consistent subgroups $\{\mathcal{C}_1, \mathcal{C}_2, \dots, \mathcal{C}_M\}$.

    \textbf{Reliability-Guided Exemplar Selection:} The third step selects one reliable exemplar for each subgroup instead of fusing several noisy 3D structures. Direct fusion can average incompatible generated shapes and produce artifacts. InfraGen therefore keeps post-optimization reconstruction quality as the primary signal and uses observation coverage as a confidence term. For each candidate instance $j \in \mathcal{C}_m$, the exemplar score is defined as
    \begin{equation}
        \Psi(j) = \text{mIoU}_{j}^{\mathrm{after}} \cdot C_{\text{num}}(j) \cdot C_{\text{disp}}(j)
    \end{equation}
    where $\text{mIoU}_{j}^{\mathrm{after}}$ is the post-optimization multi-view IoU. The two confidence terms quantify the reliability of this score from the perspectives of view count and view dispersion over the full set of valid observation views $\mathcal{V}_j$ of object $j$. Specifically, the view-count confidence is defined as
    \begin{equation}
        C_{\text{num}}(j) = \frac{\min\left(|\mathcal{V}_j|, K\right)}{K}
    \end{equation}
    and the view-dispersion confidence is defined as
    \begin{equation}
        C_{\text{disp}}(j) = \frac{\min\left(\bar{\Delta}_j, \tau_{\text{disp}}\right)}{\tau_{\text{disp}}}
    \end{equation}
    with
    \begin{equation}
        \bar{\Delta}_j = \frac{1}{|\mathcal{E}_j|}\sum_{(u,v)\in \mathcal{E}_j}(1-\cos\theta_{u,v})
    \end{equation}
    where $\mathcal{E}_j$ denotes the set of unordered view pairs constructed from $\mathcal{V}_j$, $K$ is the saturation threshold for the effective number of views, $\tau_{\text{disp}}$ is the saturation threshold for view-angle dispersion, and $\theta_{u,v}$ is the angle between the optical axes of views $u$ and $v$. The $\min(\cdot,\cdot)$ operators cap the confidence terms once the view count or dispersion reaches its saturation threshold. This score favors instances that are both well aligned after 9-DoF optimization and supported by enough diverse observations. Candidates with too few valid views are excluded from template selection.
    
    \textbf{Skeleton Extraction, Voxel Substitution, and Consistency Fallback Guard:} The selected exemplar provides the subgroup-level structural prior. The instance $j^* = \arg\max_{j \in \mathcal{C}_m} \Psi(j)$ is chosen as the exemplar, and its sparse voxel coordinates are extracted as the representative structural skeleton $\mathcal{P}_{\text{prior}} \in \mathbb{R}^{N_v \times 3}$. This point set specifies the coarse spatial distribution and topology for the subgroup. For each remaining instance $j \in \mathcal{C}_m \setminus \{j^*\}$, InfraGen replaces its coarse voxel layout with $\mathcal{P}_{\text{prior}}$ prior to the second-stage 3DGS decoding and executes a second pass of 9-DoF metric refinement. However, because visual clustering can occasionally group a structurally atypical outlier (e.g., a single-arm pole beside double-arm lamps) with an incompatible template, blindly accepting every substitution can induce negative structural transfer. InfraGen therefore enforces a zero-ground-truth per-instance multi-view consistency guard: letting $\text{mIoU}_j^{(1)}$ and $\text{mIoU}_j^{(2)}$ denote the post-optimization multi-view silhouette IoUs before and after skeleton unification, the unified model is retained only if $\text{mIoU}_j^{(2)} \ge \text{mIoU}_j^{(1)} - \Delta_{\text{guard}}$ ($\Delta_{\text{guard}} = 0.03$); otherwise, the instance automatically rolls back to its first-pass reconstruction. This lightweight self-check preserves the subgroup-level structural gains of skeleton unification while suppressing catastrophic morphological mismatch.

    \begin{table*}[!t]
        \centering
        \caption{Category-wise reconstruction accuracy and reliability across the Shanghai ($N=769$), Wuhan ($N=894$), and Nanjing ($N=1{,}183$) subsets ($2{,}846$ valid objects in total). ``Before CD'' reports the original SAM3D-Objects result before 9-DoF optimization. SR@$\tau$ denotes the percentage of valid objects whose CD is below $\tau$. CD, Pred$\rightarrow$GT, GT$\rightarrow$Pred (in m), and Avg. IoU are averaged over successful reconstructions under CD$<0.5\,\mathrm{m}$; TP and FP denote the corresponding successful and failed reconstruction counts.}
        \label{tab:category_quantitative_all}
        \renewcommand{\arraystretch}{0.95}
        \resizebox{\textwidth}{!}{%
        \begin{tabular}{llcccccccccc}
        \toprule
        City ($N$) & Category & Before CD $\downarrow$ & CD $\downarrow$ & Pred$\rightarrow$GT $\downarrow$ & GT$\rightarrow$Pred $\downarrow$ & Avg. IoU $\uparrow$ & SR@0.1\,m $\uparrow$ & SR@0.2\,m $\uparrow$ & SR@0.5\,m $\uparrow$ & TP $\uparrow$ & FP $\downarrow$ \\
        \midrule
        \multirow{12}{*}{\rotatebox{90}{Shanghai ($N=769$)}}
         & Signal Light & 0.1370 & 0.0671 & 0.0984 & 0.0358 & 0.7356 & 87.62\% & 99.05\% & 100.00\% & 105 & 0 \\
         & Street Light & 0.4139 & 0.1342 & 0.1865 & 0.0820 & 0.4206 & 44.53\% & 86.86\% & 99.27\% & 136 & 1 \\
         & Traffic Sign & 0.1378 & 0.0952 & 0.1250 & 0.0655 & 0.7207 & 67.89\% & 90.83\% & 97.25\% & 106 & 3 \\
         & Cylindrical Bollard & 0.0813 & 0.0580 & 0.0750 & 0.0409 & 0.5692 & 92.78\% & 98.33\% & 100.00\% & 180 & 0 \\
         & Spherical Bollard & 0.1181 & 0.0866 & 0.1385 & 0.0348 & 0.6415 & 86.36\% & 100.00\% & 100.00\% & 22 & 0 \\
         & Surveillance Camera & 0.1499 & 0.0751 & 0.0941 & 0.0562 & 0.6590 & 80.00\% & 95.00\% & 100.00\% & 20 & 0 \\
         & Manhole & 0.0506 & 0.0479 & 0.0555 & 0.0403 & 0.7112 & 95.12\% & 95.93\% & 96.75\% & 119 & 4 \\
         & Trash Bin & 0.1480 & 0.0717 & 0.1204 & 0.0231 & 0.7532 & 91.89\% & 100.00\% & 100.00\% & 37 & 0 \\
         & Fire Hydrant & 0.0704 & 0.0464 & 0.0580 & 0.0348 & 0.6298 & 100.00\% & 100.00\% & 100.00\% & 16 & 0 \\
         & Traffic Cone & 0.0759 & 0.0895 & 0.1241 & 0.0549 & 0.6695 & 90.00\% & 95.00\% & 100.00\% & 20 & 0 \\
        \cmidrule(lr){2-12}
         & Overall (Macro) & 0.1383 & 0.0772 & 0.1075 & 0.0468 & 0.6510 & 83.62\% & 96.10\% & 99.33\% & -- & -- \\
         & Overall (Micro) & 0.1049 & 0.0790 & 0.1076 & 0.0505 & 0.6262 & 79.84\% & 94.93\% & 98.96\% & 761 & 8 \\
        \midrule
        \multirow{12}{*}{\rotatebox{90}{Wuhan ($N=894$)}}
         & Signal Light & 0.1468 & 0.0605 & 0.0891 & 0.0320 & 0.8005 & 91.51\% & 98.11\% & 100.00\% & 106 & 0 \\
         & Street Light & 0.4156 & 0.1143 & 0.1416 & 0.0870 & 0.4798 & 55.67\% & 84.54\% & 92.78\% & 90 & 7 \\
         & Traffic Sign & 0.1589 & 0.0672 & 0.0914 & 0.0430 & 0.7927 & 83.90\% & 98.31\% & 100.00\% & 118 & 0 \\
         & Cylindrical Bollard & 0.0766 & 0.0417 & 0.0600 & 0.0234 & 0.7465 & 98.45\% & 100.00\% & 100.00\% & 129 & 0 \\
         & Spherical Bollard & 0.1032 & 0.0597 & 0.0909 & 0.0286 & 0.7679 & 94.74\% & 94.74\% & 97.37\% & 37 & 1 \\
         & Surveillance Camera & 0.1071 & 0.0500 & 0.0741 & 0.0259 & 0.6554 & 94.44\% & 97.22\% & 97.22\% & 35 & 1 \\
         & Manhole & 0.0539 & 0.0428 & 0.0467 & 0.0388 & 0.7836 & 96.32\% & 98.77\% & 98.77\% & 161 & 2 \\
         & Trash Bin & 0.1506 & 0.0572 & 0.0923 & 0.0220 & 0.8061 & 93.75\% & 100.00\% & 100.00\% & 16 & 0 \\
         & Fire Hydrant & 0.0643 & 0.0350 & 0.0517 & 0.0182 & 0.7277 & 100.00\% & 100.00\% & 100.00\% & 8 & 0 \\
         & Traffic Cone & 0.0552 & 0.0524 & 0.0755 & 0.0294 & 0.7780 & 96.72\% & 98.91\% & 99.45\% & 182 & 1 \\
        \cmidrule(lr){2-12}
         & Overall (Macro) & 0.1332 & 0.0581 & 0.0813 & 0.0348 & 0.7338 & 90.55\% & 97.06\% & 98.56\% & -- & -- \\
         & Overall (Micro) & 0.0964 & 0.0585 & 0.0792 & 0.0378 & 0.7434 & 89.93\% & 97.09\% & 98.66\% & 882 & 12 \\
        \midrule
        \multirow{12}{*}{\rotatebox{90}{Nanjing ($N=1{,}183$)}}
         & Signal Light & 0.1441 & 0.0611 & 0.0916 & 0.0307 & 0.7247 & 95.18\% & 98.80\% & 100.00\% & 83 & 0 \\
         & Street Light & 0.3469 & 0.2177 & 0.2006 & 0.2347 & 0.3987 & 9.23\% & 42.31\% & 90.00\% & 117 & 13 \\
         & Traffic Sign & 0.1235 & 0.0648 & 0.0879 & 0.0416 & 0.7169 & 79.08\% & 95.92\% & 98.47\% & 193 & 3 \\
         & Cylindrical Bollard & 0.0879 & 0.0462 & 0.0711 & 0.0214 & 0.6853 & 96.49\% & 96.49\% & 96.93\% & 221 & 7 \\
         & Spherical Bollard & 0.1115 & 0.0837 & 0.1275 & 0.0399 & 0.7085 & 75.81\% & 96.77\% & 100.00\% & 62 & 0 \\
         & Surveillance Camera & 0.1487 & 0.0652 & 0.0750 & 0.0554 & 0.6477 & 84.07\% & 92.92\% & 94.69\% & 107 & 6 \\
         & Manhole & 0.1313 & 0.1158 & 0.1215 & 0.1101 & 0.7027 & 54.00\% & 68.67\% & 83.33\% & 250 & 50 \\
         & Trash Bin & 0.1638 & 0.0708 & 0.1160 & 0.0256 & 0.7591 & 87.10\% & 96.77\% & 96.77\% & 30 & 1 \\
         & Fire Hydrant & 0.0790 & 0.0405 & 0.0583 & 0.0227 & 0.7020 & 100.00\% & 100.00\% & 100.00\% & 13 & 0 \\
         & Traffic Cone & 0.0941 & 0.0672 & 0.0967 & 0.0377 & 0.6328 & 88.89\% & 96.30\% & 100.00\% & 27 & 0 \\
        \cmidrule(lr){2-12}
         & Overall (Macro) & 0.1431 & 0.0833 & 0.1046 & 0.0620 & 0.6678 & 76.98\% & 88.49\% & 96.02\% & -- & -- \\
         & Overall (Micro) & 0.1272 & 0.0896 & 0.1060 & 0.0733 & 0.6659 & 70.50\% & 83.26\% & 93.24\% & 1103 & 80 \\
        \bottomrule
        \end{tabular}%
        }
    \end{table*}

    \begin{figure*}[t]
        \centering
        \includegraphics[width=\textwidth]{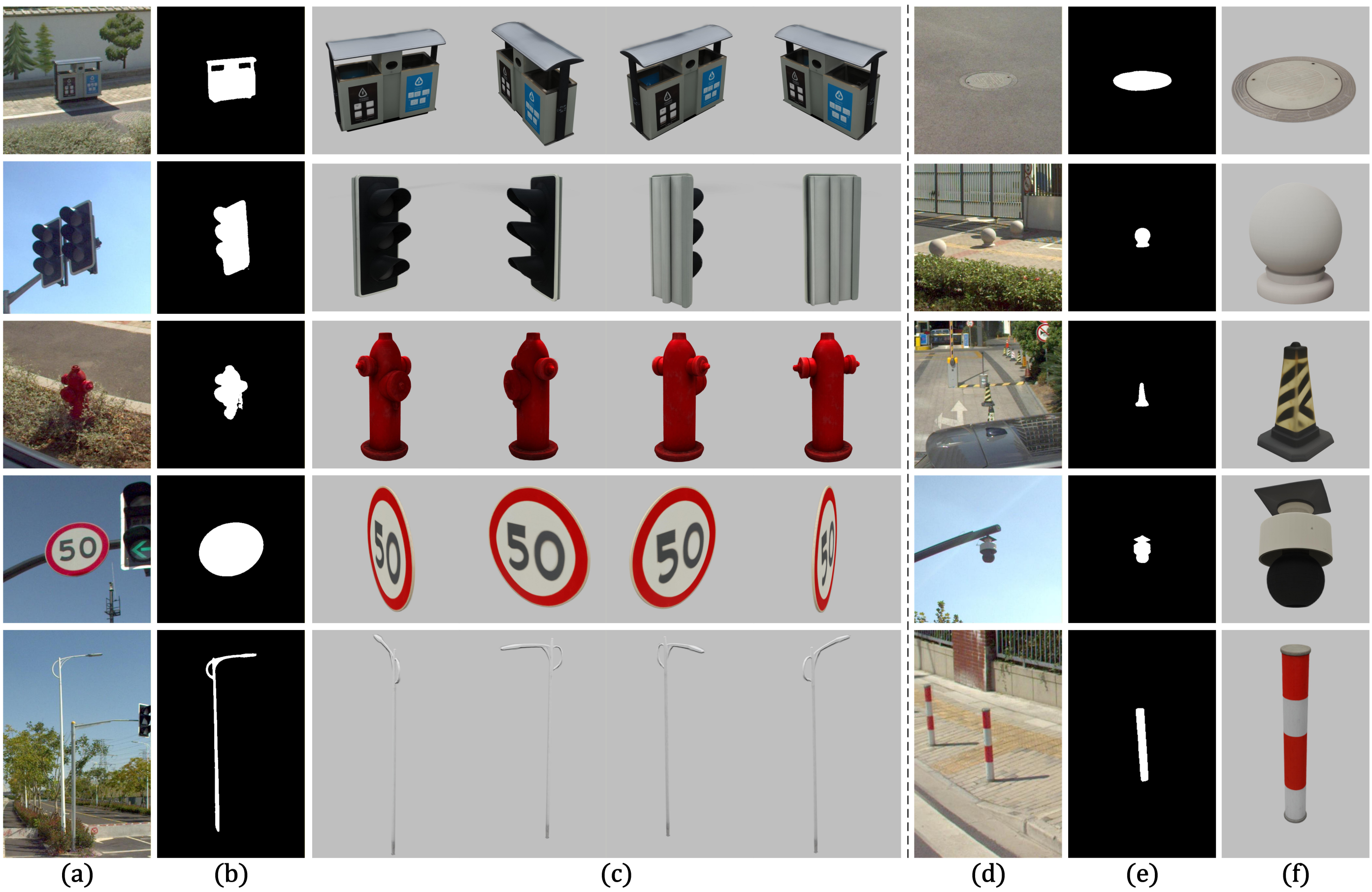}
        \caption{Qualitative reconstruction examples across diverse infrastructure categories. For each object, (a)/(d) shows the selected primary street-view crop, (b)/(e) shows the corresponding foreground mask, and (c)/(f) shows rendered views of the reconstructed 3D Gaussian model. The examples cover representative roadside assets, including trash bins, signal lights, fire hydrants, traffic signs, street lights, manholes, bollards, traffic cones, and surveillance cameras, illustrating the category coverage of the single-view SAM3D-Objects generation and its subsequent refinement within InfraGen.}
        \label{fig:qualitative_generation_gallery}
    \end{figure*}

    \section{Experiments and Results}

    \subsection{Experimental Setup}
    \textbf{\textbullet~Dataset.} InfraGen is evaluated on the WHU-Infra3D dataset \citep{liu2026whuinfra3d}, which contains street-view panoramic imagery, calibrated sensor poses, and instance-level 2D/3D annotations for diverse roadside infrastructure categories captured from vehicular platforms. Based on these annotations, we construct the object-centric inputs used by InfraGen, including cross-view RGB crops, corresponding instance masks, calibrated camera parameters, and coarse 3D object centers. In this study, we report results across all three cities in WHU-Infra3D—Shanghai ($N=769$), Wuhan ($N=894$), and Nanjing ($N=1{,}183$), totaling 2,846 objects with valid 3D LiDAR reference point clouds across 10 categories—to explicitly examine cross-city behavior. These three subsets are collected with distinct Mobile Mapping System (MMS) platforms across different years---AS-900HL for Shanghai in 2018, HiScan-Z for Wuhan in 2021, and KZH1750 for Nanjing in 2024---and exhibit substantial differences in urban layouts, sampling baselines, lighting conditions, object densities, occlusion patterns, and infrastructure appearances. Therefore, the three-city evaluation is not merely a geographical split; it reflects practical domain gaps caused by sensing hardware, capture time, scene structure, and city-specific asset morphology. As an optimization-based reconstruction framework, InfraGen is tested on all available objects in the evaluated subsets, and no train/validation split is involved.

    \textbf{\textbullet~Key implementation details.} To accelerate refinement, the initial 3D Gaussian primitives are spatially downsampled with a voxel size of $0.01\,\mathrm{m}$ during optimization and mapped back to full resolution with the best historical parameters upon convergence. The 9-DoF Test-Time Optimization (TTO) employs the Adam optimizer for up to $T_{\max}=350$ iterations with an initial learning rate of $0.1$, an exponential decay factor of $0.1^{1/T_{\max}}$, and gradient norm clipping at $1.0$. Early stopping is triggered if the loss fails to improve by at least $2.0\times 10^{-4}$ for 35 consecutive steps after a 50-iteration warm-up. The objective function is configured with six empirical weights: $\lambda_{m}=1.0$, $\lambda_{i}=1.0$, $\lambda_{b}=10.0$ (soft-box temperature $\tau_{\text{box}}=0.01$, Smooth $L_1$ $\beta=1.0$), $\lambda_{d}=50.0$ ($\gamma=0.4$), $\lambda_{z}=0.1$, and $\lambda_{u}=10.0$. For \textit{Street Light}, the minimum viewing-distance gate is set to $d_{\min}=10.0\,\mathrm{m}$; for axially symmetric categories (\textit{Cylindrical Bollard}, \textit{Spherical Bollard}, \textit{Traffic Cone}, and \textit{Fire Hydrant}), the horizontal scale aspect ratio $s_x/s_y$ is locked. Differentiable rendering is executed via the \textit{gsplat} backend, and all runtime benchmarks are measured serially on a single NVIDIA RTX 4090 GPU under Linux. For structural unification, DINOv2 (ViT-B/14) extracts 768-D embeddings from $518\times 518$ square-padded foreground crops; average-linkage clustering uses a default similarity threshold of $\tau_{\text{sim}}=0.70$ ($0.75$ for \textit{Cylindrical Bollard} and $0.82$ for \textit{Street Light}). Subgroup-level exemplar skeletons are extracted exclusively for groups with at least 3 instances; candidates are scored with saturation thresholds $K=10$ (minimum 3 views) and $\tau_{\text{disp}}=0.5$. High-variance \textit{Traffic Sign} instances are excluded from skeleton unification, and the per-instance multi-view consistency fallback guard uses $\Delta_{\text{guard}}=0.03$.
    
    \textbf{\textbullet~Evaluation metrics.} Reconstruction quality is evaluated using Chamfer Distance (CD), Average multi-view IoU, and Success Rate. CD measures the overall geometric discrepancy between the reconstructed shape and the available reference geometry, where lower values indicate better accuracy. Specifically, the symmetric bidirectional Chamfer distance is defined as
    \begin{equation}
        \mathrm{CD}_{\mathrm{L2}}(P,G)=\frac{1}{2}\left( \frac{1}{|P|}\sum_{p\in P}\min_{g\in G}\|p-g\|_2 + \frac{1}{|G|}\sum_{g\in G}\min_{p\in P}\|g-p\|_2 \right)
    \end{equation}
    where $P$ and $G$ denote the reconstructed and reference point sets, respectively, $|P|$ and $|G|$ are their cardinalities, and $\|p-g\|_2$ is the Euclidean distance between two 3D points. We report both \textbf{micro-averaged CD} (instance-weighted across all successful reconstructions with CD$<0.5\,\mathrm{m}$) and \textbf{macro-averaged CD} (equal weight across the 10 categories) to avoid bias from class-frequency imbalance. Average multi-view IoU evaluates the consistency between rendered object masks and observed instance masks across all valid views, where higher values indicate better projective alignment. Success Rate (SR@$\tau$) is defined as the percentage of all valid objects achieving CD$<\tau$, with CD$<0.5\,\mathrm{m}$ serving as the default success criterion (TP/FP counts). In addition, the two directed Chamfer components from the prediction to the reference geometry (Pred$\rightarrow$GT) and from the reference geometry to the prediction (GT$\rightarrow$Pred) are also reported to separately reflect over-completion and under-coverage effects. However, it should be noted that the reference point clouds, derived from vehicular LiDAR scans, may themselves be incomplete due to scanning angle limitations, self-occlusion, and inter-object occlusion. For instance, the backsides of roadside assets are frequently missing. Consequently, Pred$\rightarrow$GT may overestimate the true geometric error for methods that reconstruct complete geometry beyond the observed GT regions, and GT$\rightarrow$Pred serves as the more conservative indicator of geometric fidelity under such conditions.

    \subsection{Quantitative Results}
    Category-wise quantitative performance of InfraGen on WHU-Infra3D is reported separately for the Shanghai, Wuhan, and Nanjing subsets using CD, Average multi-view IoU, and Success Rate under three CD thresholds. The two directed Chamfer terms Pred$\rightarrow$GT and GT$\rightarrow$Pred are additionally provided for finer geometric diagnosis. The detailed numerical results are summarized in Table~\ref{tab:category_quantitative_all}.

    \begin{figure*}[t]
        \centering
        \includegraphics[width=\textwidth]{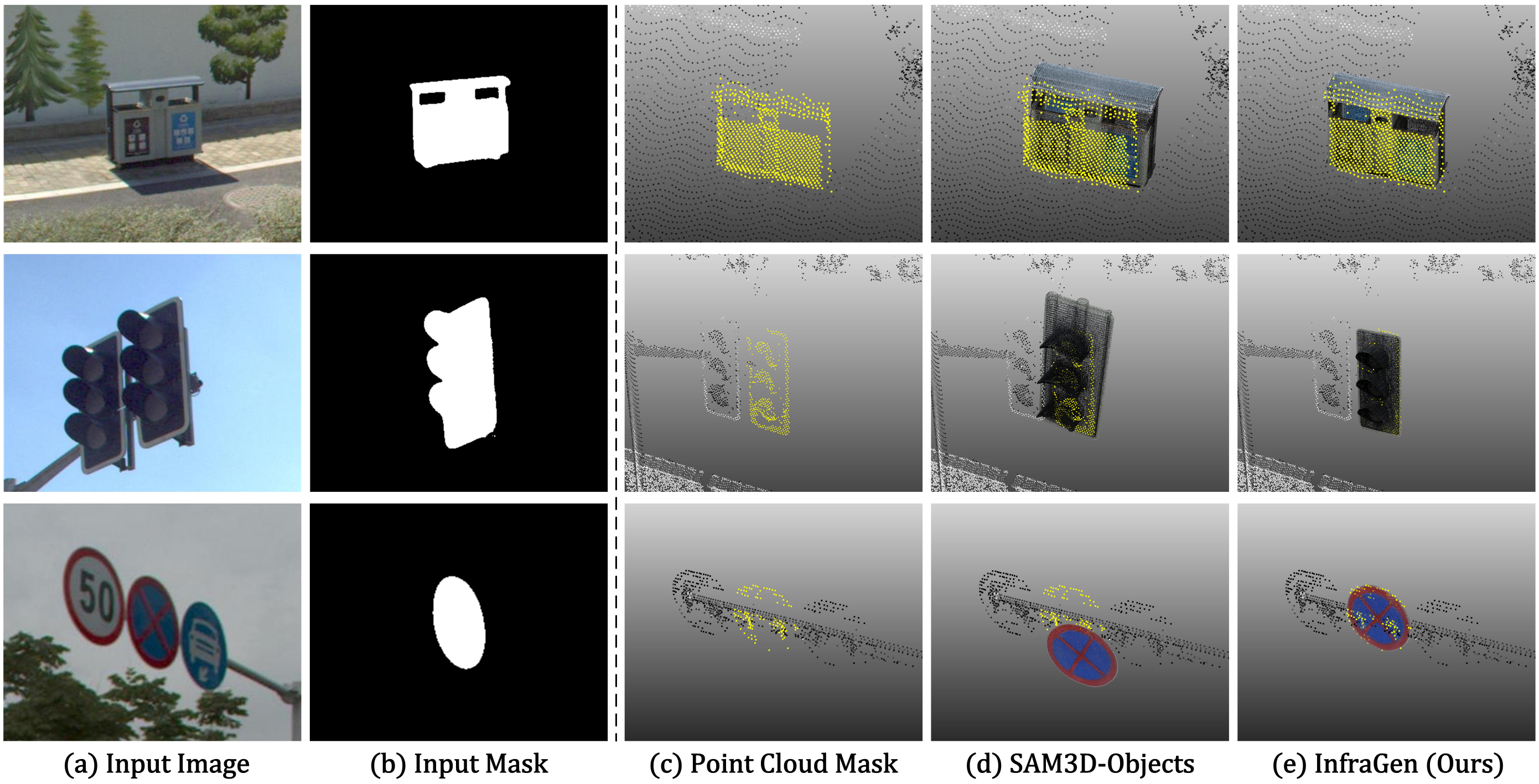}
        \caption{Visualization of geometry-informed 9-DoF optimization. For each example, the figure presents: (a) Input Image, (b) Input Mask, (c) Reference LiDAR Point Cloud Mask (yellow dots), (d) the initial generated 3D shape from SAM3D-Objects overlaid with the reference point cloud, and (e) the final aligned result of InfraGen (Ours) overlaid with the reference point cloud. The point cloud is used here solely for visualization and accuracy verification; it is not an input to the proposed method.}
        \label{fig:qualitative_9dof}
    \end{figure*}

    The city-wise category results first show that the 9-DoF optimization and skeleton unification substantially improve metric alignment across all three evaluated urban domains. On the Shanghai subset ($N=769$), InfraGen reduces the overall micro-averaged CD from 0.1049\,m for the initial SAM3D-Objects reconstruction to 0.0790\,m (macro-averaged CD from 0.1383\,m to 0.0772\,m); on the Wuhan subset ($N=894$), it reduces micro-averaged CD from 0.0964\,m to 0.0585\,m (macro-averaged CD from 0.1332\,m to 0.0581\,m); and on the Nanjing subset ($N=1{,}183$), it reduces micro-averaged CD from 0.1272\,m to 0.0896\,m (macro-averaged CD from 0.1431\,m to 0.0833\,m). This consistent reduction confirms that the generated complete shape is accurately anchored to the real-world coordinate frame through the proposed multi-view geometric constraints.

    The three city subsets also reveal clear cross-city domain variations. Wuhan achieves the highest overall projective consistency and strict-threshold accuracy, with a micro Avg. IoU of 0.7434 and an SR@0.1\,m of 89.93\%, compared with 0.6262 and 79.84\% on Shanghai and 0.6659 and 70.50\% on Nanjing. This gap aligns with the sensing and environmental differences across the three cities, which were captured by distinct MMS platforms across six years and exhibit markedly different road cross-sections, canopy occlusion, and object densities. In particular, elongated \textit{Street Light} poles remain the hardest category across all three cities (CD of 0.1342\,m in Shanghai, 0.1143\,m in Wuhan, and 0.2177\,m in Nanjing), while \textit{Manhole} in Nanjing exhibits higher error (0.1158\,m CD, 83.33\% SR@0.5\,m vs. 0.0479\,m / 96.75\% in Shanghai and 0.0428\,m / 98.77\% in Wuhan) due to numerous low-grazing-angle pavement captures and sparse frame visibility.

    The multi-threshold results further distinguish strict metric accuracy from overall reconstruction reliability. Under the default CD$<0.5\,\mathrm{m}$ criterion, InfraGen successfully reconstructs 761 of 769 valid objects in Shanghai (98.96\%), 882 of 894 in Wuhan (98.66\%), and 1,103 of 1,183 in Nanjing (93.24\%), corresponding to a three-city aggregate success rate of 96.49\% (2,746 of 2,846 objects). Under stricter thresholds, SR@0.1\,m reaches 79.84\% in Shanghai, 89.93\% in Wuhan, and 70.50\% in Nanjing (79.13\% overall), while SR@0.2\,m reaches 94.93\%, 97.09\%, and 83.26\% (90.76\% overall).

    Compact and regularly shaped infrastructure categories achieve high precision across all three cities even under the strictest 0.1\,m threshold. \textit{Fire Hydrant} reaches 100.00\% SR@0.1\,m in all three cities (0.0464\,m, 0.0350\,m, and 0.0405\,m CD in Shanghai, Wuhan, and Nanjing), while \textit{Signal Light} (100.00\% SR@0.5\,m in all three cities; 87.62\%--95.18\% SR@0.1\,m), \textit{Cylindrical Bollard} (92.78\%--98.45\% SR@0.1\,m), \textit{Trash Bin} (87.10\%--93.75\% SR@0.1\,m), and \textit{Traffic Cone} (88.89\%--96.72\% SR@0.1\,m) maintain consistently strong cross-city accuracy. In contrast, \textit{Manhole} (56 failures, mainly in Nanjing) and \textit{Street Light} (21 failures) account for 77 of the 100 total failures across all 2,846 evaluated objects under the 0.5\,m threshold.

    \subsection{Qualitative Analysis}
    Qualitative visualization is further provided to examine how InfraGen behaves under realistic sparse street-view conditions. Beyond numerical metrics, this analysis reveals whether the reconstructed assets are structurally complete, metrically stable, and visually consistent across viewpoints.

    \begin{figure*}[t]
        \centering
        \includegraphics[width=\textwidth]{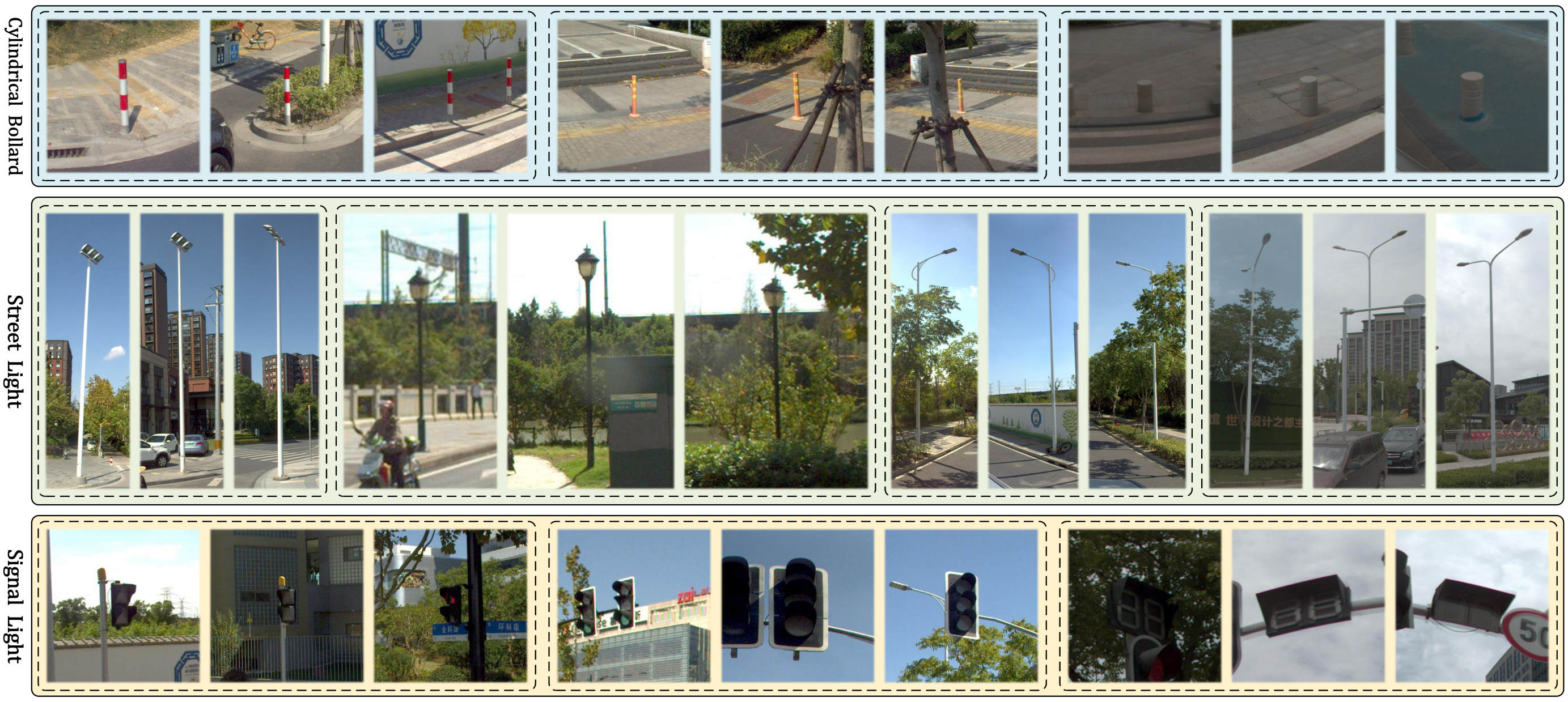}
        \caption{Visualization of intra-class subgroup discovery for representative infrastructure categories. Each dashed box contains objects grouped into a morphology-consistent subgroup based on DINOv2 feature clustering. The examples show that visually similar instances are successfully organized into coherent structural subtypes, providing the basis for the subsequent exemplar selection.}
        \label{fig:qualitative_subgroups}
    \end{figure*}

    \begin{figure*}[t]
        \centering
        \includegraphics[width=\textwidth]{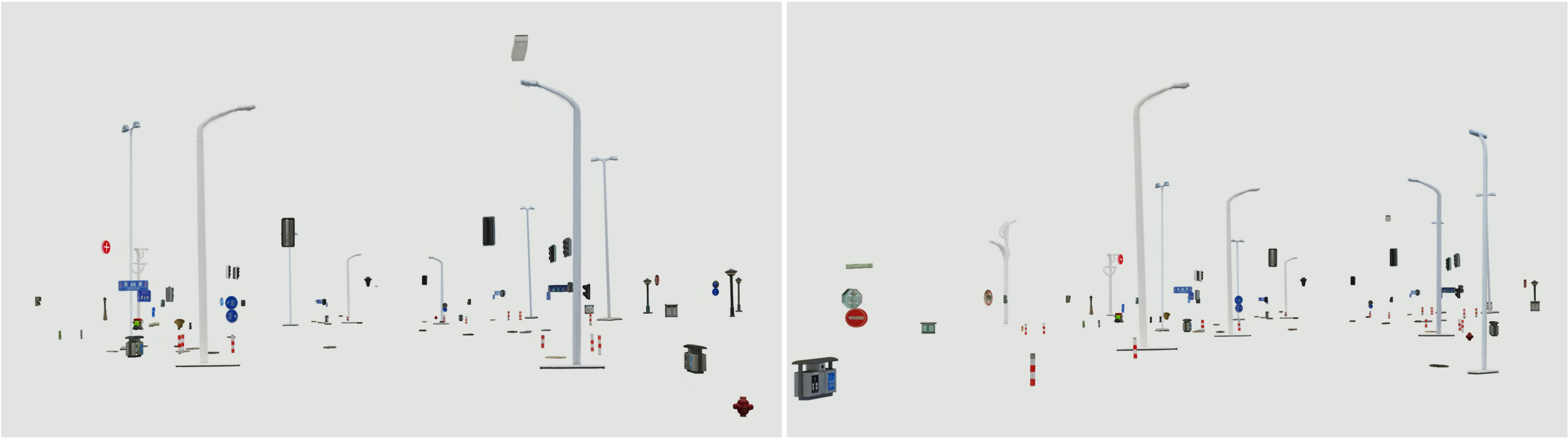}
        \caption{Scene-level 3D reconstruction results of all roadside infrastructure assets in two diverse urban road snippets. The coherently populated 3D assets indicate that InfraGen can scale from object-centric processing to scene-level digital twin applications.}
        \label{fig:scene_model}
    \end{figure*}

    \begin{figure*}[t]
        \centering
        \includegraphics[width=\textwidth]{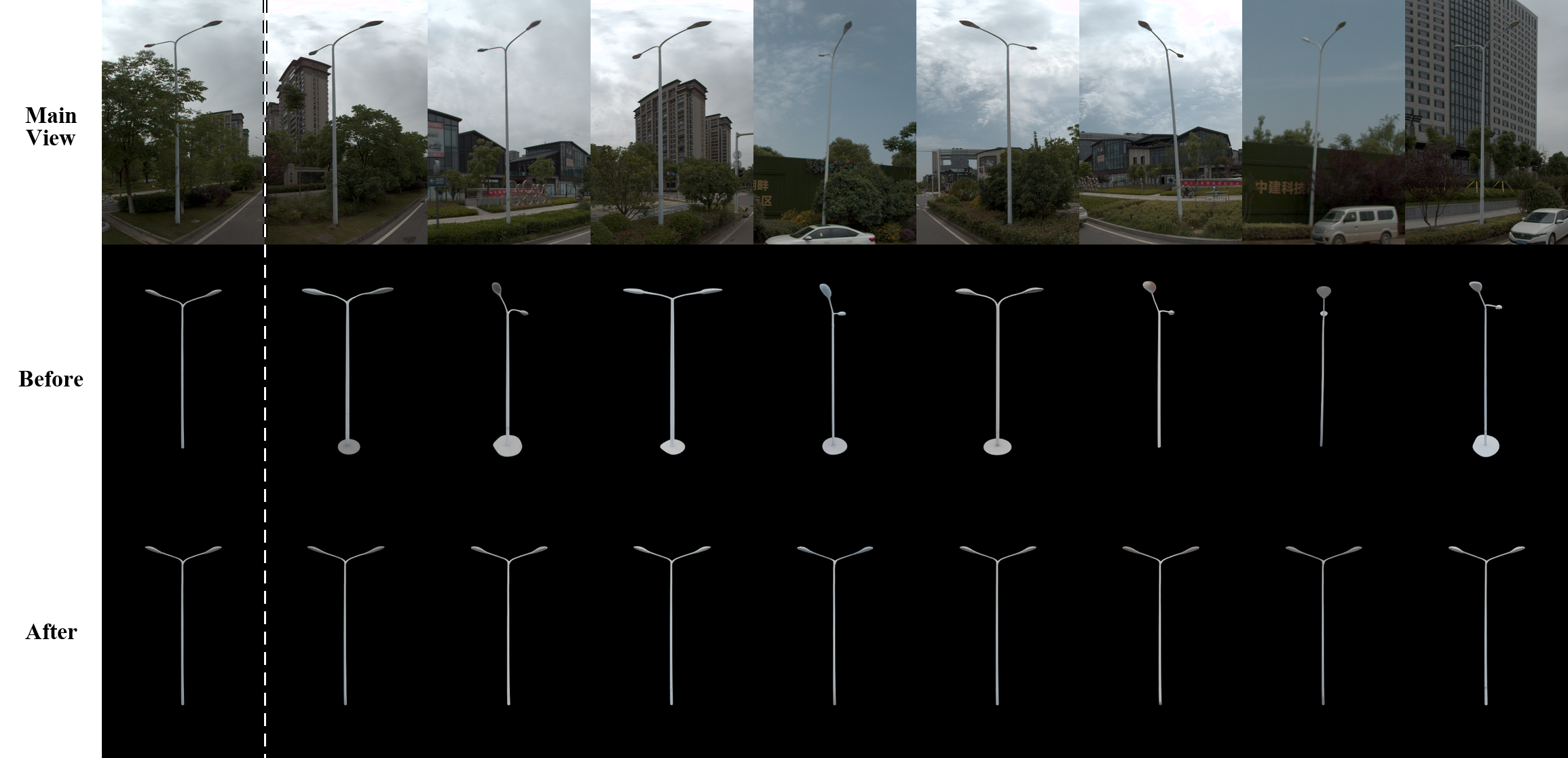}
        \caption{Qualitative effect of consensus-driven skeleton unification on representative street-light instances. The first column is the selected subgroup exemplar and is separated from the remaining instances by a dashed line. The first row shows the corresponding primary-view crops, while the second and third rows show the reconstructed objects before and after skeleton unification, respectively. The unified results reduce generation-induced structural outliers such as missing, asymmetric, or inconsistent lamp-arm layouts.}
        \label{fig:qualitative_skeleton_unification}
    \end{figure*}

    \begin{table*}[t]
        \centering
        \caption{Quantitative comparison of InfraGen against representative baselines across the Shanghai ($N=769$), Wuhan ($N=894$), Nanjing ($N=1{,}183$), and combined ($N=2{,}846$) subsets of WHU-Infra3D. Micro CD (MicCD), Macro CD (MacCD), Pred$\rightarrow$GT, GT$\rightarrow$Pred (in m), and Avg. IoU are evaluated over successful reconstructions (CD$<0.5\,\mathrm{m}$); SR@$\tau$ is computed over all valid objects; ``Empty'' denotes the number of objects yielding zero reconstructed 3D points. Best values in each block are shown in bold.}
        \label{tab:comparative_study}
        \resizebox{\textwidth}{!}{%
        \begin{tabular}{llcccccccccc}
        \toprule
        City ($N$) & Method & MicCD $\downarrow$ & MacCD $\downarrow$ & Pred$\rightarrow$GT $\downarrow$ & GT$\rightarrow$Pred $\downarrow$ & SR@0.1\,m $\uparrow$ & SR@0.2\,m $\uparrow$ & SR@0.5\,m $\uparrow$ & Empty $\downarrow$ & Avg. IoU $\uparrow$ \\
        \midrule
        \multirow{4}{*}{Shanghai (769)}
         & COLMAP (Known-Pose) & 0.1374 & 0.1308 & 0.1187 & 0.1560 & 31.73\% & 60.60\% & 73.60\% & 159 & -- \\
         & Depth Anything 3 & 0.1957 & 0.2016 & 0.3020 & 0.0894 & 18.99\% & 44.21\% & 74.38\% & 5 & -- \\
         & SAM3D-Objects & 0.1049 & 0.1383 & 0.1210 & 0.0889 & 50.72\% & 73.34\% & 80.88\% & \textbf{0} & 0.3671 \\
         & \textbf{InfraGen (Ours)} & \textbf{0.0790} & \textbf{0.0772} & \textbf{0.1076} & \textbf{0.0505} & \textbf{79.84\%} & \textbf{94.93\%} & \textbf{98.96\%} & \textbf{0} & \textbf{0.6262} \\
        \midrule
        \multirow{4}{*}{Wuhan (894)}
         & COLMAP (Known-Pose) & 0.1092 & 0.1027 & 0.0814 & 0.1370 & 43.85\% & 68.90\% & 75.28\% & 211 & -- \\
         & Depth Anything 3 & 0.1392 & 0.1582 & 0.1874 & 0.0909 & 38.26\% & 68.57\% & 86.35\% & 16 & -- \\
         & SAM3D-Objects & 0.0964 & 0.1332 & 0.1034 & 0.0895 & 62.86\% & 79.19\% & 87.36\% & \textbf{0} & 0.4426 \\
         & \textbf{InfraGen (Ours)} & \textbf{0.0585} & \textbf{0.0581} & \textbf{0.0792} & \textbf{0.0378} & \textbf{89.93\%} & \textbf{97.09\%} & \textbf{98.66\%} & \textbf{0} & \textbf{0.7434} \\
        \midrule
        \multirow{4}{*}{Nanjing (1,183)}
         & COLMAP (Known-Pose) & 0.1082 & 0.1044 & \textbf{0.1025} & 0.1140 & 53.93\% & 71.51\% & 82.76\% & 105 & -- \\
         & Depth Anything 3 & 0.1890 & 0.1868 & 0.3017 & 0.0764 & 20.29\% & 46.75\% & 75.66\% & 34 & -- \\
         & SAM3D-Objects & 0.1272 & 0.1431 & 0.1337 & 0.1208 & 43.79\% & 69.32\% & 82.50\% & \textbf{0} & 0.3818 \\
         & \textbf{InfraGen (Ours)} & \textbf{0.0896} & \textbf{0.0833} & 0.1060 & \textbf{0.0733} & \textbf{70.50\%} & \textbf{83.26\%} & \textbf{93.24\%} & \textbf{0} & \textbf{0.6659} \\
        \midrule
        \multirow{4}{*}{Overall (2,846)}
         & COLMAP (Known-Pose) & 0.1159 & 0.1126 & 0.1002 & 0.1317 & 44.76\% & 67.74\% & 77.93\% & 475 & -- \\
         & Depth Anything 3 & 0.1735 & 0.1822 & 0.2623 & 0.0847 & 25.58\% & 52.92\% & 78.67\% & 55 & -- \\
         & SAM3D-Objects & 0.1113 & 0.1382 & 0.1204 & 0.1022 & 51.65\% & 73.51\% & 83.59\% & \textbf{0} & 0.3979 \\
         & \textbf{InfraGen (Ours)} & \textbf{0.0767} & \textbf{0.0729} & \textbf{0.0978} & \textbf{0.0556} & \textbf{79.13\%} & \textbf{90.76\%} & \textbf{96.49\%} & \textbf{0} & \textbf{0.6798} \\
        \bottomrule
        \end{tabular}%
        }
    \end{table*}

    \begin{table}[t]
        \centering
        \caption{Per-instance runtime comparison (in s/object) measured serially on the same NVIDIA RTX 4090 Linux workstation across the Shanghai ($N=769$), Wuhan ($N=894$), and Nanjing ($N=1{,}183$) subsets. The weighted average accounts for the evaluated instance counts ($N=2{,}846$).}
        \label{tab:runtime_efficiency}
        \resizebox{\columnwidth}{!}{%
        \begin{tabular}{lcccc}
        \toprule
        Method & Shanghai & Wuhan & Nanjing & Weighted Avg. \\
        \midrule
        COLMAP (Known-Pose) & 303.57 & 166.83 & 514.82 & 348.43 \\
        Depth Anything 3 & \textbf{4.01} & \textbf{2.35} & \textbf{8.56} & \textbf{5.38} \\
        InfraGen (Pass 1 / w/o SU) & 9.58 & 9.15 & 11.53 & 10.26 \\
        InfraGen (Full) & 16.27 & 16.37 & 18.57 & 17.26 \\
        \bottomrule
        \end{tabular}%
        }
    \end{table}

    \begin{table*}[t]
        \centering
        \caption{Unified ablation study of InfraGen on the Wuhan subset ($N=894$ valid objects). The top six rows ablate individual loss terms from the first-pass 9-DoF optimization (\textit{w/o SU}), the seventh row retains all six losses without Skeleton Unification (\textit{InfraGen w/o SU}), and the bottom row is the full InfraGen pipeline with consistency-guarded Skeleton Unification. Distance metrics are in m over CD$<0.5\,\mathrm{m}$; Avg. IoU is averaged over all 894 instances; FP denotes failures under CD$<0.5\,\mathrm{m}$. Best values are in bold.}
        \label{tab:ablation_study}
        \resizebox{\textwidth}{!}{%
        \begin{tabular}{llccccccccc}
        \toprule
        Stage & Variant & MicCD $\downarrow$ & MacCD $\downarrow$ & Pred$\rightarrow$GT $\downarrow$ & GT$\rightarrow$Pred $\downarrow$ & SR@0.1\,m $\uparrow$ & SR@0.2\,m $\uparrow$ & SR@0.5\,m $\uparrow$ & FP $\downarrow$ & Avg. IoU $\uparrow$ \\
        \midrule
        \multirow{7}{*}{Pass 1 (TTO)}
         & w/o $\mathcal{L}_{\text{MSE}}$ & 0.0635 & 0.0631 & 0.0853 & 0.0416 & 87.25\% & 95.75\% & 98.66\% & 12 & 0.7318 \\
         & w/o $\mathcal{L}_{\text{IoU}}$ & 0.0844 & 0.0859 & 0.0939 & 0.0749 & 70.69\% & 93.62\% & 97.65\% & 21 & 0.5005 \\
         & w/o $\mathcal{L}_{\text{box}}$ & 0.0682 & 0.0704 & 0.0856 & 0.0509 & 83.78\% & 90.83\% & 96.09\% & 35 & 0.7203 \\
         & w/o $\mathcal{L}_{\text{dist}}$ & 0.0643 & 0.0643 & 0.0902 & 0.0385 & 86.69\% & 95.41\% & 98.55\% & 13 & 0.7273 \\
         & w/o $\mathcal{L}_{\text{depth}}$ & 0.0632 & 0.0631 & 0.0861 & 0.0402 & 86.80\% & 95.41\% & 98.32\% & 15 & 0.7318 \\
         & w/o $\mathcal{L}_{\text{upright}}$ & 0.0667 & 0.0658 & 0.0879 & 0.0456 & 85.57\% & 95.41\% & \textbf{98.77\%} & \textbf{11} & 0.7311 \\
        \cmidrule(lr){2-11}
         & InfraGen (w/o SU) & 0.0623 & 0.0622 & 0.0846 & 0.0399 & 87.14\% & 95.86\% & 98.43\% & 14 & 0.7321 \\
        \midrule
        Full Pipeline & \textbf{InfraGen (Full)} & \textbf{0.0585} & \textbf{0.0581} & \textbf{0.0792} & \textbf{0.0378} & \textbf{89.93\%} & \textbf{97.09\%} & 98.66\% & 12 & \textbf{0.7386} \\
        \bottomrule
        \end{tabular}%
        }
    \end{table*}

    \textbf{Generative Initialization:} Fig.~\ref{fig:qualitative_generation_gallery} presents representative reconstructions for multiple roadside infrastructure categories. Starting from a selected primary-view crop and its foreground mask, the SAM3D-Objects model produces a complete single-view 3D initialization with category-relevant structural completeness and appearance plausibility. This figure therefore primarily highlights the broad category coverage and generative expressiveness of the underlying 3D model, while also illustrating its suitability as an initialization for the subsequent 9-DoF metric refinement in InfraGen.

    \textbf{Geometry-Informed 9-DoF Alignment:} Fig.~\ref{fig:qualitative_9dof} demonstrates the effect of the geometry-informed optimization. As indicated by the overlay of the reference point cloud (yellow dots), the initial complete structural reconstructions generated by SAM3D-Objects suffer from noticeable spatial drift, scale mismatches, and orientation errors in the metric space. By incorporating multi-view geometry constraints, the proposed 9-DoF optimization in InfraGen successfully corrects these translation, scale, and rotation discrepancies, achieving strict metric alignment with the physical world while preserving structural integrity. It should be emphasized that the reference point cloud in this figure is used exclusively for visualization and accuracy verification, rather than as an input for the reconstruction.

    \textbf{Intra-Class Subgroup Discovery:} Fig.~\ref{fig:qualitative_subgroups} visualizes the intra-class subgroup discovery results. Objects within the same semantic category are further partitioned into morphology-consistent subgroups, showing that the DINOv2-based clustering can effectively capture structural commonalities and subtype-level variations among repeated infrastructure assets. These subgroupings serve as the morphologically coherent units for the subsequent exemplar selection.

    \textbf{Skeleton Unification:} Fig.~\ref{fig:qualitative_skeleton_unification} further illustrates the effect of transferring a reliable exemplar skeleton within a morphology-consistent street-light subgroup. The first column shows the selected exemplar, whose skeleton is transferred to the remaining instances shown to the right of the dashed separator. Independent generation can produce conspicuous structural outliers, including missing branches, one-sided lamp arms, and inconsistent junction layouts, even when the primary-view observations depict the same underlying asset design. After skeleton substitution and the final 3DGS decoding and refinement step, the reconstructed instances exhibit a more consistent two-arm topology and closer agreement with the observed morphology.

    \textbf{Scene-Level Visualization:} Fig.~\ref{fig:scene_model} presents all modeled roadside infrastructure across two full scenes. The large-scale rendering demonstrates the capability of InfraGen in reconstructing aligned and consistent high-fidelity digital assets for comprehensive urban environments.

    \subsection{Comparative Study}
    To evaluate InfraGen against alternative reconstruction paradigms under identical sparse street-view inputs and calibrated camera poses, we report per-city and combined benchmarks across the Shanghai ($N=769$), Wuhan ($N=894$), and Nanjing ($N=1{,}183$) subsets ($2{,}846$ valid objects in total). Three representative baselines are implemented with strengthened, domain-appropriate configurations to ensure fair comparison:
    \begin{itemize}
        \item \textbf{COLMAP (Known-Pose)} \citep{schoenberger2016colmap}: camera intrinsics and extrinsics are fixed to known calibrated poses, followed by feature triangulation, geometric PatchMatch Multi-View Stereo (512\,px resolution), and multi-view instance mask voting to isolate foreground 3D points.
        \item \textbf{Depth Anything 3} \citep{lin2025depth}: a feed-forward multi-view depth foundation model that directly accepts the externally provided camera extrinsics; to suppress background bleeding along thin infrastructure boundaries, we apply 2\,px mask erosion, multi-view depth consistency voting, and statistical outlier removal before point-cloud evaluation.
        \item \textbf{SAM3D-Objects} \citep{chen2026sam}: the direct single-view generative 3D baseline, evaluated under the identical primary-view selection protocol and depth-prior initialization used by InfraGen prior to 9-DoF optimization.
    \end{itemize}

\begin{figure*}[!t]
        \centering
        \includegraphics[width=0.82\textwidth]{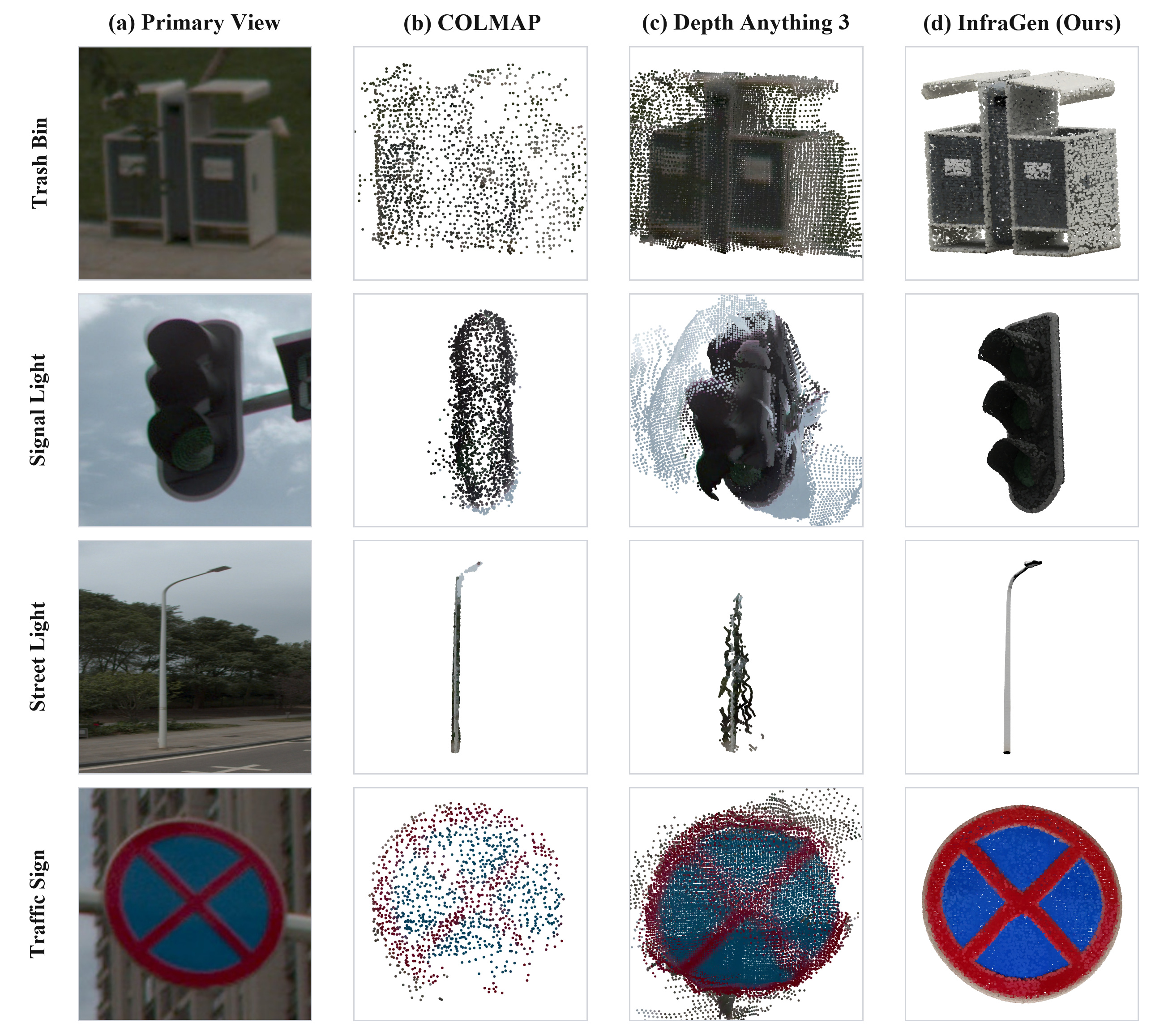}
        \caption{Same-viewpoint true-color qualitative comparison against representative baselines on four infrastructure categories (trash bin, signal light, street light, and traffic sign). Columns show: (a) selected primary street-view crop, (b) COLMAP (Known-Pose), (c) Depth Anything 3, and (d) InfraGen (Ours). COLMAP suffers from sparse and incomplete surfaces, Depth Anything 3 exhibits boundary halos and floating artifacts on thin structures, whereas InfraGen recovers complete, clean, and metrically aligned 3D geometry.}
        \label{fig:comparative_visualization}
    \end{figure*}

    Detailed quantitative comparisons are presented in Table~\ref{tab:comparative_study}, with same-viewpoint true-color qualitative comparisons in Fig.~\ref{fig:comparative_visualization} and same-GPU runtime benchmarks in Table~\ref{tab:runtime_efficiency}. Across the combined three-city benchmark ($N=2{,}846$), InfraGen outperforms all baselines across every metric, achieving SR@0.1\,m, SR@0.2\,m, and SR@0.5\,m of 79.13\%, 90.76\%, and 96.49\%, respectively, with a micro-averaged CD of 0.0767\,m (macro-averaged CD of 0.0729\,m) and zero empty reconstructions. Compared with the strongest baseline, SAM3D-Objects (51.65\%, 73.51\%, and 83.59\% across the three thresholds; MicCD 0.1113\,m), InfraGen improves SR@0.1\,m by 27.48 percentage points and SR@0.5\,m by 12.90 percentage points while reducing MicCD by 31.1\% (and MacCD by 47.3\%).

    The comparison also highlights the distinct failure modes of correspondence-based MVS and feed-forward depth fusion under sparse street-view capture. Even with known poses and geometric PatchMatch MVS, \textbf{COLMAP (Known-Pose)} produces 475 completely empty reconstructions across the three cities (159 in Shanghai, 211 in Wuhan, and 105 in Nanjing—mostly low-texture manholes, traffic cones, and thin poles) and reaches only 44.76\% SR@0.1\,m and 77.93\% SR@0.5\,m. Although its denser baseline in Nanjing yields a slightly lower Pred$\rightarrow$GT error there (0.1025\,m vs. 0.1060\,m) by retaining only conservatively matched patches, its high overall GT$\rightarrow$Pred error (0.1317\,m) confirms severe surface incompleteness, as clearly visible in Fig.~\ref{fig:comparative_visualization}(b). \textbf{Depth Anything 3} achieves higher coarse coverage (78.67\% SR@0.5\,m, 55 empty predictions) and the lowest runtime (5.38\,s/object), yet its strict-threshold accuracy drops sharply (25.58\% SR@0.1\,m) with a large Pred$\rightarrow$GT error (0.2623\,m) caused by boundary depth halos and floating background artifacts around slender poles and sign edges (Fig.~\ref{fig:comparative_visualization}(c)). By contrast, \textbf{SAM3D-Objects} yields zero empty predictions and complete object topology, but lacks real-world metric alignment (Avg. IoU 0.3979, MicCD 0.1113\,m). InfraGen preserves this structural completeness while anchoring scale, pose, and subgroup morphology, raising Avg. IoU to 0.6798 and nearly halving GT$\rightarrow$Pred error (0.1022\,m to 0.0556\,m).

    Table~\ref{tab:runtime_efficiency} further compares per-instance serial runtime on the same NVIDIA RTX 4090 Linux workstation. COLMAP requires an average of 348.43\,s/object across the three cities (303.57\,s in Shanghai, 166.83\,s in Wuhan, and 514.82\,s in Nanjing, where higher multi-view frame counts amplify PatchMatch stereo cost). InfraGen scales gently across view density, requiring only 10.26\,s/object for Pass 1 (generative initialization plus 9-DoF TTO) and 17.26\,s/object amortized for the full pipeline including skeleton unification—achieving a \textbf{20.2$\times$ speedup} over known-pose COLMAP while delivering substantially higher geometric accuracy and completeness.

    \subsection{Ablation Study}
    Ablation experiments on the Wuhan subset ($N=894$) analyze the six geometric loss terms in the 9-DoF optimization and the consensus-driven skeleton unification (SU) pipeline separately (Table~\ref{tab:ablation_study}).

    \textbf{Role of Individual Geometric Constraints:} Removing the soft silhouette IoU loss ($\mathcal{L}_{\text{IoU}}$) causes the sharpest degradation in both projective alignment and metric accuracy, dropping Avg. IoU from 0.7321 to 0.5005, increasing MicCD from 0.0623\,m to 0.0844\,m, and reducing SR@0.1\,m by 16.45 percentage points (87.14\% to 70.69\%). Removing the differentiable soft bounding-box term ($\mathcal{L}_{\text{box}}$) causes the largest drop in reconstruction reliability: failures under CD$<0.5\,\mathrm{m}$ more than double (from 14 to 35, SR@0.5\,m dropping to 96.09\%) and MicCD rises to 0.0682\,m, confirming its critical role against over-shrinkage under partial occlusion. Removing the upright prior ($\mathcal{L}_{\text{upright}}$) degrades MicCD to 0.0667\,m and lowers SR@0.1\,m to 85.57\% because slender poles and signs tilt out of the ground normal plane. Omitting the EDT distance-field penalty ($\mathcal{L}_{\text{dist}}$), depth anchoring ($\mathcal{L}_{\text{depth}}$), or pixel MSE ($\mathcal{L}_{\text{MSE}}$) degrades MicCD to 0.0643\,m, 0.0632\,m, and 0.0635\,m, respectively, showing that all six constraints contribute complementary gradients.

    \textbf{Effect of Skeleton Unification and Consistency Guard:} Adding consensus-driven skeleton unification with the per-instance mIoU fallback guard on top of the full 6-loss first pass (\textit{InfraGen w/o SU} $\rightarrow$ \textit{InfraGen Full}) strictly improves \emph{every} metric simultaneously on Wuhan: MicCD drops from 0.0623\,m to 0.0585\,m, MacCD from 0.0622\,m to 0.0581\,m, and both directed terms decrease (Pred$\rightarrow$GT from 0.0846\,m to 0.0792\,m and GT$\rightarrow$Pred from 0.0399\,m to 0.0378\,m); meanwhile, SR@0.1\,m rises by +2.79 percentage points (87.14\% to 89.93\%), SR@0.2\,m by +1.23 points (95.86\% to 97.09\%), SR@0.5\,m to 98.66\% (failures reduced from 14 to 12), and Avg. IoU improves from 0.7321 to 0.7386. Isolating the consistency guard on Wuhan shows that direct skeleton unification without the guard already improves MicCD to 0.0587\,m (SR@0.1\,m 89.82\%, SR@0.2\,m 96.76\%, 13 failures), while adding the $\Delta_{\text{guard}}=0.03$ rollback guard further refines MicCD to 0.0585\,m, raises SR@0.2\,m to 97.09\%, and eliminates an additional failure case caused by intra-subgroup morphological mismatch.

    Cross-city verification confirms that these gains generalize without negative transfer. On Shanghai ($N=769$), guarded skeleton unification reduces MicCD from 0.0821\,m to 0.0790\,m (MacCD from 0.0792\,m to 0.0772\,m), raises SR@0.1\,m from 77.11\% to 79.84\%, SR@0.2\,m from 93.63\% to 94.93\%, SR@0.5\,m from 98.83\% to 98.96\%, and Avg. IoU (over CD$<0.5\,\mathrm{m}$, consistent with Table~\ref{tab:category_quantitative_all}) from 0.6210 to 0.6262. On Nanjing ($N=1{,}183$), it similarly reduces MicCD from 0.0910\,m to 0.0896\,m, improves SR@0.1\,m from 69.74\% to 70.50\%, SR@0.2\,m from 82.59\% to 83.26\%, SR@0.5\,m from 93.15\% to 93.24\%, and raises Avg. IoU from 0.6644 to 0.6659. Combined with the visual regularization in Fig.~\ref{fig:qualitative_skeleton_unification}, these results demonstrate that consistency-guarded skeleton unification enhances both subgroup structural coherence and instance-level metric accuracy across all three cities.

    \subsection{Limitations and Failure Analysis}
\begin{figure}[!t]
        \centering
        \includegraphics[width=\columnwidth]{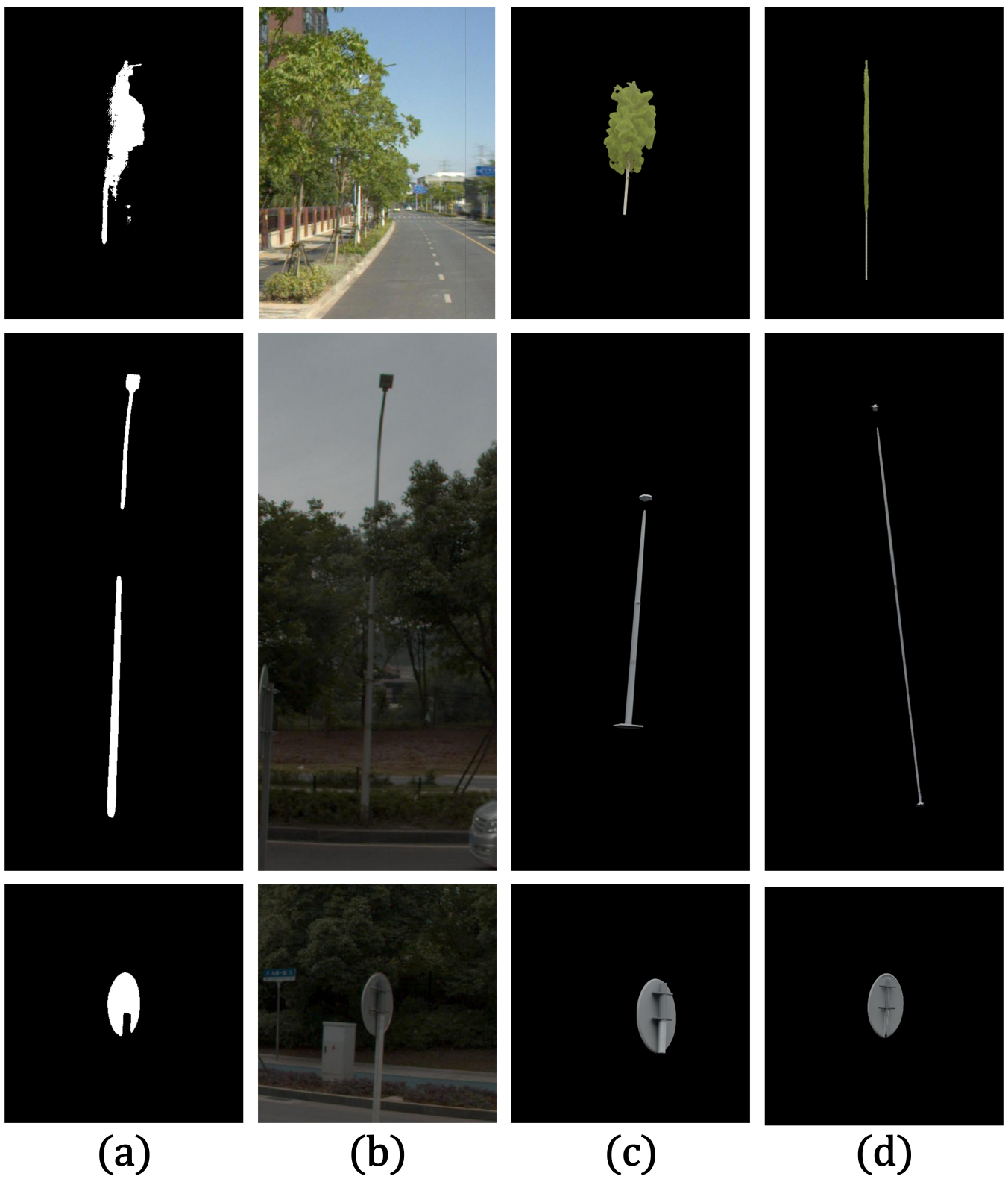}
        \caption{Qualitative failure cases highlighting the limitations of the framework. Columns present: (a) input mask, (b) input image, (c) initial generated 3D shape, and (d) final optimized result. The rows illustrate failures caused by mask corruption from foliage occlusion (top), pole-midsection occlusion and initial generation distortion (middle), and missing frontal textures due to back-view selection (bottom).}
        \label{fig:qualitative_failures}
    \end{figure}

    Fig.~\ref{fig:qualitative_failures} examines representative failure cases that highlight the remaining limitations of the current pipeline. When severe foliage occlusion occurs (top row), adjacent tree canopies bleed into the foreground mask and mislead the single-view generator into synthesizing extraneous tree-like geometry that 9-DoF pose refinement cannot remove. Similarly, when midsection occlusion splits a slender pole mask into disconnected segments (middle row), the initial generated 3D shape from SAM3D-Objects suffers from severe axial distortion or disconnection, trapping subsequent 9-DoF optimization in a distorted local alignment. Furthermore, the framework inherits a fundamental limitation of single-view generative models: when all available observations view only the backside of a planar asset (e.g., a traffic sign, bottom row), the model recovers its geometric silhouette but lacks visual evidence to reconstruct the frontal sign graphics.

    % -----------------------------------------------------------
    % 5. CONCLUSION
    % -----------------------------------------------------------
    \section{Conclusion}
    \label{sec:conclusion}
    This study addresses the gap between visually plausible generative shape completion and geometrically constrained reconstruction of roadside infrastructure. We presented InfraGen, a test-time optimization framework that converts single-view generative 3D outputs into metric-anchored and morphology-consistent roadside infrastructure assets. The 9-DoF optimization anchors generated objects to real-world metric space using sparse multi-view masks, camera calibration, and upstream 3D coordinate priors, while the consensus-driven skeleton unification module with per-instance multi-view consistency guarding improves both subgroup morphological coherence and instance-level metric accuracy across repeated asset instances. On the Shanghai, Wuhan, and Nanjing subsets of WHU-Infra3D ($2{,}846$ valid objects), InfraGen reduces overall micro-averaged Chamfer Distance from 0.1113\,m to 0.0767\,m (macro-averaged from 0.1382\,m to 0.0729\,m), increases reconstruction success rate from 83.59\% to 96.49\% (SR@0.1\,m from 51.65\% to 79.13\%), and outperforms strengthened COLMAP (Known-Pose), Depth Anything 3, and SAM3D-Objects across all overall accuracy metrics while running 20.2$\times$ faster than COLMAP on the same GPU.
    
    The results demonstrate the value of combining generative shape priors with multi-view geometric constraints and subgroup-level structural regularization for reconstruction from sparse street-view observations. The framework remains sensitive to the selected primary view: severe occlusion, corrupted masks, or erroneous initial generation can still cause incorrect geometry or missing frontal textures. Future work will focus on more robust occlusion-aware view selection and on integrating multi-modal priors or temporally continuous observations to improve structural completeness and texture fidelity in complex urban scenes.
            
    \section*{Declaration of Interests}
        The authors declare that they have no known competing financial interests or personal relationships that could have appeared to influence the work reported in this paper.
        
    \section*{Acknowledgment}
        This work was jointly supported by the Innovative Research Group Project of Natural Science Foundation of Hubei Province (No. 2026AFA026), the National Natural Science Foundation of China (No. 42571521), and the Key Research and Development Program of Hubei Provincial Technological Innovation (No. 2025BEB011).

% \section*{References}
\bibliography{rmfile}

\end{document}